\documentclass[10pt,twocolumn,letterpaper]{article}

\usepackage[pagenumbers]{cvpr}
\usepackage{multirow}

\usepackage{etoc}

\definecolor{cvprblue}{rgb}{0.21,0.49,0.74}
\usepackage[pagebackref,breaklinks,colorlinks,allcolors=cvprblue]{hyperref}

\AtEndPreamble{
  \crefname{appendix}{Sec.}{Secs.}\Crefname{appendix}{Section}{Sections}
  \crefname{subappendix}{Sec.}{Secs.}\Crefname{subappendix}{Section}{Sections}}

\def\confName{CVPR}
\def\confYear{2027}

\title{What Does Topography Tell a Flood Map Downscaling Model? \\ An Empirical Study of Topographic Guidance}

\author{
Zihao Luo$^{1}$ \quad
Zhonghou Xu$^{2}$\thanks{\mbox{Correspondence to: Zhonghou Xu \textless{}zhonghou.xu@earthsciences.nz\textgreater{}}} \quad
Conrad Zorn$^{1}$ \quad
Emily M. Lane$^{3}$ \quad
Jingfeng Zhang$^{4,5}$ \\[0.6em]
{\normalsize $^{1}$Department of Civil and Environmental Engineering, University of Auckland, Auckland, New Zealand} \\
{\normalsize $^{2}$Earth Sciences New Zealand, Hamilton, New Zealand \quad $^{3}$Earth Sciences New Zealand, Christchurch, New Zealand} \\
{\normalsize $^{4}$Institute of Trustworthy Embodied AI, Fudan University, Shanghai, China} \\
{\normalsize $^{5}$Shanghai Key Laboratory of Multimodal Embodied AI, Shanghai, China}
}

\begin{document}
\maketitle
\etocdepthtag.toc{mtmain}
\begin{abstract}
Simulating accurate, high-resolution flood maps with hydrodynamic models on fine grids is computationally expensive and time-consuming for large catchments.
A cheaper and faster alternative is to simulate the flood on a coarse grid and then apply flood map downscaling, which refines the resulting flood maps onto a fine grid.
To address the ill-posedness of the refinement, flood map downscaling should be formulated as a guided super-resolution problem, with the fine-grid topography as the guidance.
However, most of the recent studies simply incorporate the fine-grid topography and fuse it with the coarse-grid flood map at a single scale.
What the topography tells a flood map downscaling model remains poorly understood.
Therefore, we conduct an empirical study of topographic guidance on a public benchmark.
We first compare, to our knowledge, all open-source flood map downscaling models.
With the strongest of them, the Topography-Guided Progressive Focused Transformer (TG-PFT), we remove and perturb the topographic features, vary the fusion strategy of the fine-grid topography, and evaluate the model under rainfall outside the training distribution and in an unseen catchment.
Results show that topographic guidance improves the prediction of the flood extent and the water depths, with most of this improvement provided by the digital elevation model (DEM).
Fusing the fine-grid topography at every scale from the coarse to the fine grid outperforms fusing it at a single scale or omitting it altogether.
The advantage of this multi-scale topographic guidance over single-scale fusion increases with the downscaling factor.
Furthermore, topographic guidance improves out-of-distribution generalization and cross-catchment transferability.
Our code will be made publicly available.
\end{abstract}

\begin{figure*}[t]
  \centering
  \includegraphics[width=\textwidth]{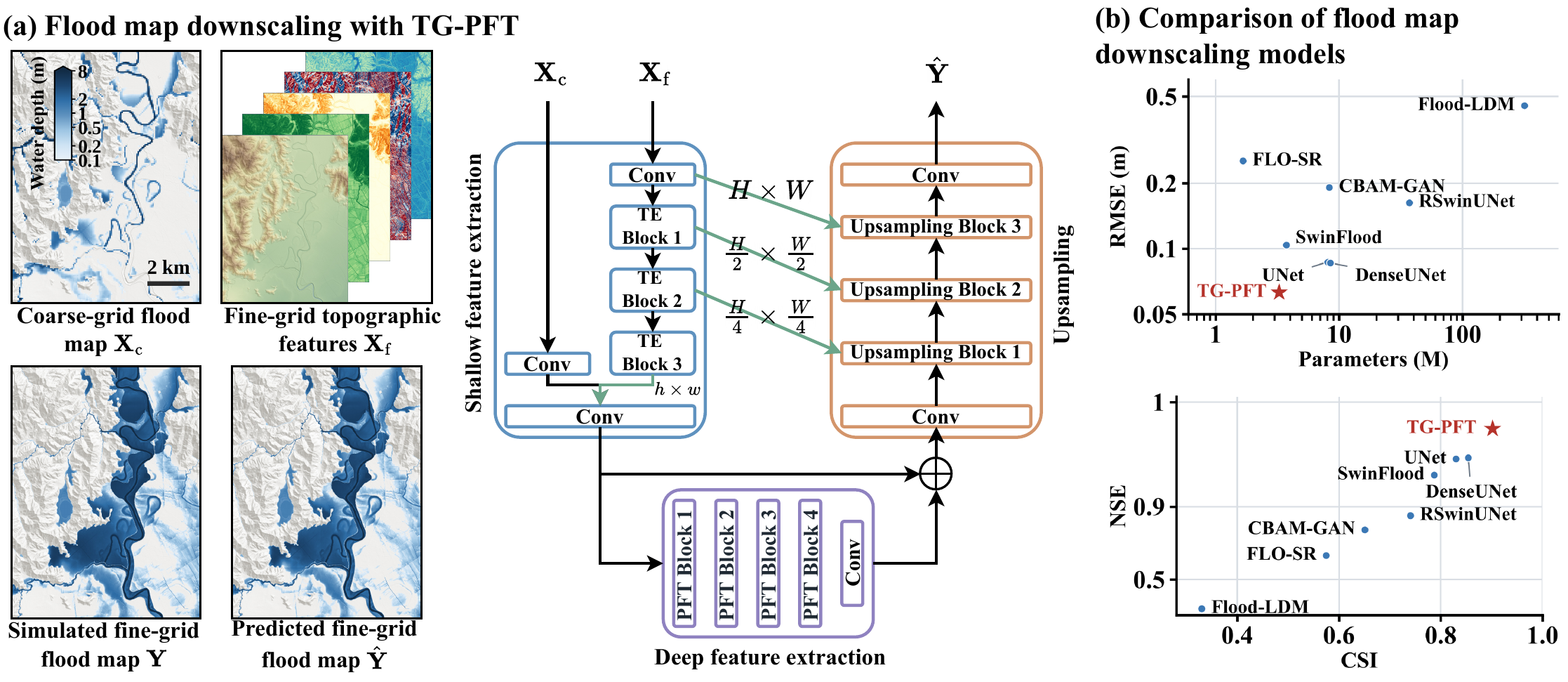}
  \caption{
  (a) The maps cover a floodplain window on the 100-year Return Period test set at 28~h, and the cosine of the aspect and the AOI mask of $\mathbf{X}_\mathrm{f}$ are not shown.
  TG-PFT is drawn for a downscaling factor ($s$) of $8$, at which the topography encoder (TE) and the upsampling module each have $n = \log_2 s = 3$ blocks, one for each factor of two.
  The green arrows denote multi-scale topographic guidance, which fuses the fine-grid topography at the $n + 1 = 4$ scales from the coarse grid ($h \times w$) to the fine grid ($H \times W$).
  (b) Results of all open-source flood map downscaling models on the 100-year Return Period test set at $s = 8$, as in \cref{tab:benchmark}.
  The symbols are defined in \cref{sec:Preliminaries}.
  }
  \label{fig:teaser}
\end{figure*}

\section{Introduction}
\label{sec:Introduction}

In 2026, floods brought by Tropical Storm Maysak killed at least 159 people in southern China~\cite{AP2026Maysak}, and flash floods killed at least 108 in Kenya~\cite{Reuters2026Kenyan}.
Worldwide, the number of people living in areas exposed to a once-in-a-century flood was estimated at 1.6~billion in 2020, and is expected to increase to 1.9~billion by 2100~\cite{rogers2025role}.
Flood warning and emergency response can reduce this toll only if flood maps are timely, accurate, and spatially detailed~\cite{song2025rapid}.
Physically based hydrodynamic models on fine grids produce accurate, high-resolution flood maps~\cite{harang2026flood}, but are computationally expensive and time-consuming to run for large catchments~\cite{he2023deep}.
Coarse grids cut the simulation time to minutes at the cost of detail and accuracy~\cite{herath2025subgrid,bryant2024resolution}.

Flood map downscaling breaks this trade-off.
A hydrodynamic model first simulates the flood on a coarse grid, and flood map downscaling then refines the resulting coarse-grid flood map onto a fine grid~\cite{schumann2014downscaling,bryant2024resolution}.
The coarse-grid flood map is simulated on a smoothed topography with reduced ponding areas and flattened slopes~\cite{he2023deep}.
The refinement is therefore ill-posed, as a coarse-grid flood map may correspond to many fine-grid flood maps~\cite{he2023deep,wang2020deep}.
To address this non-uniqueness, flood map downscaling should be formulated as a guided super-resolution problem, with the fine-grid topography used as a prior to guide the refinement and constrain the solution~\cite{lutio2019guided,zhong2023guided,luo2026ptgpft}.
The topography is a physical control on the flood, governing where water collects and how fast it moves~\cite{hawker2018perspectives}.

Recent studies use deep learning models from image super-resolution to learn the refinement, and most of them simply add the fine-grid topography to the model input~\cite{he2023deep,yin2024fast,song2025rapid,song2025swinflood,herath2025subgrid,song2026enhancing,neo2026flood}.
Others omit it altogether~\cite{choi2025flo,shen2026attention}.
To our knowledge, only one study has so far formulated flood map downscaling as a guided super-resolution problem and explicitly used the fine-grid topography as guidance at multiple scales to improve performance~\cite{luo2026ptgpft}, as shown in \cref{fig:teaser}a.
Yet what the topography tells a flood map downscaling model has never been systematically investigated.

We therefore conduct an empirical study of topographic guidance in flood map downscaling on the public benchmark of \citet{luo2026ptgpft}.
We compare all currently available open-source flood map downscaling models~\cite{he2023deep,song2025rapid,shen2026attention,choi2025flo,song2025swinflood,song2026enhancing,neo2026flood,luo2026ptgpft}.
As shown in \cref{fig:teaser}b, the Topography-Guided Progressive Focused Transformer (TG-PFT)~\cite{luo2026ptgpft} is the state-of-the-art model.
Therefore, we study topographic guidance with TG-PFT.
We remove and perturb the fine-grid topographic features, vary the scales at which the fine-grid topography is fused, and evaluate the model under rainfall outside the training distribution and in an unseen catchment.
Our study focuses on three questions, each followed by a summary of our findings.

\textbf{Q1.} \textit{What does topographic guidance contribute to flood map downscaling, and how?}
A: Topographic guidance improves the delineation of the flood extent and the prediction of water depths.
Using the digital elevation model (DEM) alone retains most of this improvement, yet during inference the model is far more sensitive to perturbing the features derived from the DEM, such as the slope, than to perturbing the DEM itself.

\textbf{Q2.} \textit{How should the fine-grid topography be exploited as guidance in flood map downscaling?}
A: The fine-grid topography should be fused at every scale from the coarse to the fine grid.
The improvement from this multi-scale topographic guidance also holds for SAT~\cite{tran2026sat}, a state-of-the-art single-image super-resolution model, and increases with the downscaling factor.

\textbf{Q3.} \textit{Does topographic guidance improve out-of-distribution generalization and cross-catchment transferability in flood map downscaling?}
A: Yes. With topographic guidance, the model generalizes better to heavier rainfall, unseen rainfall patterns, a historical event, and an unseen catchment.
It also transfers better to the unseen catchment, whether fine-tuned or trained from scratch on a small dataset of that catchment.

\section{Related Work}
\label{sec:RelatedWork}

\paragraph{Flood map downscaling.}
The hydrodynamic model simulates the temporal evolution of the flood on the coarse grid~\cite{song2025rapid,song2025swinflood}, and flood map downscaling then recovers the spatial detail unresolved by the coarse grid~\cite{he2023deep,yin2024fast}.
Early studies post-processed the coarse-grid flood map with the fine-grid DEM~\cite{schumann2014downscaling,sampson2015high}, and subsequent studies further introduced hydraulic rules~\cite{rucker2021downscaling,bryant2024resolution}.
Other studies instead trained classical machine learning models, such as artificial neural networks~\cite{carreau2021pca} and sparse Gaussian processes~\cite{fraehr2022upskilling,fraehr2023development,fraehr2024assessment,tan2025efficient}, on paired coarse- and fine-grid flood maps.
Recent studies have regarded the refinement as an image super-resolution problem~\cite{song2025rapid} and developed deep learning models to solve it.
These models fall into four families by architecture: UNets~\cite{he2023deep,yin2024fast,song2025rapid,herath2025subgrid,shen2026attention}, post-upsampling super-resolution models~\cite{song2025swinflood,choi2025flo}, Swin Transformer UNets~\cite{song2026enhancing}, and latent diffusion models~\cite{neo2026flood}.

These studies differ in how they exploit the fine-grid topography.
Most of them take it as a model input and fuse it with the coarse-grid flood map at a single scale~\cite{he2023deep,yin2024fast,song2025rapid,song2025swinflood,herath2025subgrid,song2026enhancing}.
Flood-LDM~\cite{neo2026flood} takes the DEM as a conditioning signal in the latent space.
FLO-SR~\cite{choi2025flo} and CBAM-GAN~\cite{shen2026attention} do not use the fine-grid topography.
Unlike these models, TG-PFT~\cite{luo2026ptgpft} introduces multi-scale topographic guidance, which fuses the fine-grid topography at every scale from the coarse to the fine grid.

The fine-grid topography used in flood map downscaling models is represented by topographic features~\cite{he2023deep,yin2024fast,song2025rapid,song2025swinflood,luo2026ptgpft}, which include the DEM, the roughness length, and DEM-derived features such as the slope, the aspect, and the topographic wetness index (TWI), a function of upslope contributing area and local slope that quantifies topographic water accumulation~\cite{beven1979physically}.
\citet{neo2026flood} showed that including the DEM in Flood-LDM reduced the mean squared error by more than half.
\citet{herath2025subgrid} found little or no gain from the flow accumulation and the height above the nearest drainage, two more input channels derived from the DEM.
The contribution of each topographic feature other than the DEM has not been measured.
The robustness of flood map downscaling models to corruptions~\cite{hendrycks2019benchmarking,dong2023benchmarking} in topography, such as noise, misalignment, or a lower resolution, has not been evaluated either.

\paragraph{Guided super-resolution.}
Guided super-resolution reconstructs a high-resolution target image from a low-resolution one with the help of a paired high-resolution guidance image from a different domain~\cite{lutio2019guided,zhong2023guided}.
How to take full advantage of the guidance image remains a challenge in this task~\cite{zhong2023guided}.
Early methods transferred the structures of the guidance image through joint filtering~\cite{kopf2007joint,he2012guided} or optimization with higher-order regularization~\cite{ferstl2013image}.
Among deep learning models, DJF~\cite{li2016deep} fuses the guidance features once, whereas MSG-Net~\cite{hui2016depth} fuses them at every scale of the upsampling and outperforms its single-scale variant.
Later models learn spatially variant kernels for each pixel~\cite{kim2021deformable} or progressively aggregate the features of multiple parallel branches~\cite{ye2020pmbanet}.
Others select which structures of the guidance image to transfer, using frequency components~\cite{he2021towards,zhao2022discrete} or attention~\cite{yuan2023recurrent}.
More recently, DORNet~\cite{wang2025dornet} addresses the unknown degradation of real-world depth data, DuCos~\cite{yan2025ducos} uses foundation models as prompts for robustness and generalization, and LapNet~\cite{zhong2026dual} combines a manually designed graph Laplacian prior with a deep implicit prior through deep unfolding.
In flood map downscaling, the guidance image is the fine-grid topography, a physical control on the flood rather than another observation of it~\cite{hawker2018perspectives,luo2026ptgpft}.
Whether fusion strategies developed for observations also suit such a physical control has yet to be explored.

\begin{table*}[t]
  \centering
  \small
  \setlength{\tabcolsep}{3pt}
  \caption{
  Performance of TG-PFT, the seven existing flood map downscaling models, and the bicubic interpolation on the 100-year Return Period test set at $s = 8$.
  Results are computed over all cells within the AOI in the upper part and within each level of flooding severity in the lower part.
  At each level, the precision and the recall assess the classification of each cell as in that level or not, and the RMSE is computed over the cells of that level in $\mathbf{Y}$.
  The non-flooding level is omitted, as it covers most cells and has a precision and a recall above 0.95 in every row.
  The RMSE is given in meters and the PSNR in decibels.
  For TG-PFT, the mean over three random seeds is given, with the standard deviation as a subscript.
  The arrows indicate whether lower ($\downarrow$) or higher ($\uparrow$) values are better.
  Results style: \textbf{best}, \underline{second best}.
  }
  \label{tab:benchmark}
  \begin{tabular*}{\textwidth}{@{\extracolsep{\fill}}lcccccccc@{}}
    \toprule
    Model & RMSE~$\downarrow$ & NSE~$\uparrow$ & Correlation $\rho$~$\uparrow$ & Precision~$\uparrow$ & Recall~$\uparrow$ & CSI~$\uparrow$ & PSNR~$\uparrow$ & SSIM~$\uparrow$ \\
    \midrule
    Bicubic interpolation & 0.590 & $-$0.597 & 0.335 & 0.423 & 0.625 & 0.337 & 31.28 & 0.938 \\
    UNet~\cite{he2023deep} & 0.087 & 0.965 & \underline{0.983} & 0.899 & 0.915 & 0.830 & 47.91 & \underline{0.993} \\
    DenseUNet~\cite{song2025rapid} & \underline{0.086} & \underline{0.966} & \underline{0.983} & \underline{0.955} & 0.890 & \underline{0.854} & \underline{48.05} & \underline{0.993} \\
    CBAM-GAN~\cite{shen2026attention} & 0.191 & 0.833 & 0.913 & 0.905 & 0.699 & 0.651 & 41.10 & 0.976 \\
    FLO-SR~\cite{choi2025flo} & 0.253 & 0.706 & 0.842 & 0.848 & 0.641 & 0.575 & 38.64 & 0.970 \\
    SwinFlood~\cite{song2025swinflood} & 0.104 & 0.950 & 0.975 & 0.848 & \underline{0.916} & 0.787 & 46.36 & 0.991 \\
    RSwinUNet~\cite{song2026enhancing} & 0.163 & 0.878 & 0.938 & 0.903 & 0.803 & 0.740 & 42.46 & 0.984 \\
    Flood-LDM~\cite{neo2026flood} & 0.454 & 0.053 & 0.433 & 0.408 & 0.633 & 0.330 & 33.56 & 0.939 \\
    \midrule
    TG-PFT~\cite{luo2026ptgpft} & \textbf{0.063}\textsubscript{$\pm$0.002} & \textbf{0.982}\textsubscript{$\pm$0.001} & \textbf{0.991}\textsubscript{$\pm$0.000} & \textbf{0.969}\textsubscript{$\pm$0.001} & \textbf{0.929}\textsubscript{$\pm$0.000} & \textbf{0.902}\textsubscript{$\pm$0.001} & \textbf{50.73}\textsubscript{$\pm$0.21} & \textbf{0.996}\textsubscript{$\pm$0.000} \\
    \bottomrule
  \end{tabular*}
  \par\medskip
  \begin{tabular*}{\textwidth}{@{\extracolsep{\fill}}lccccccccc@{}}
    \toprule
    \multirow{2}{*}{Model} & \multicolumn{3}{c}{Slight flooding} & \multicolumn{3}{c}{Severe flooding} & \multicolumn{3}{c}{Extreme flooding} \\
    \cmidrule(lr){2-4} \cmidrule(lr){5-7} \cmidrule(lr){8-10}
     & Precision~$\uparrow$ & Recall~$\uparrow$ & RMSE~$\downarrow$ & Precision~$\uparrow$ & Recall~$\uparrow$ & RMSE~$\downarrow$ & Precision~$\uparrow$ & Recall~$\uparrow$ & RMSE~$\downarrow$ \\
    \midrule
    Bicubic interpolation & 0.143 & 0.274 & 1.081 & 0.126 & 0.208 & 1.249 & 0.340 & 0.383 & 2.443 \\
    UNet~\cite{he2023deep} & 0.593 & \underline{0.666} & \underline{0.182} & 0.631 & 0.654 & 0.270 & 0.944 & 0.889 & 0.528 \\
    DenseUNet~\cite{song2025rapid} & \underline{0.735} & 0.633 & 0.200 & \underline{0.680} & 0.674 & 0.295 & 0.943 & \underline{0.901} & \underline{0.514} \\
    CBAM-GAN~\cite{shen2026attention} & 0.567 & 0.401 & 0.277 & 0.593 & 0.472 & 0.479 & 0.923 & 0.742 & 1.231 \\
    FLO-SR~\cite{choi2025flo} & 0.409 & 0.286 & 0.367 & 0.436 & 0.343 & 0.594 & 0.855 & 0.667 & 1.628 \\
    SwinFlood~\cite{song2025swinflood} & 0.514 & 0.649 & 0.194 & 0.567 & \underline{0.685} & \underline{0.258} & \underline{0.954} & 0.867 & 0.644 \\
    RSwinUNet~\cite{song2026enhancing} & 0.577 & 0.467 & 0.331 & 0.545 & 0.500 & 0.500 & 0.884 & 0.823 & 0.983 \\
    Flood-LDM~\cite{neo2026flood} & 0.102 & 0.280 & 0.752 & 0.141 & 0.212 & 0.958 & 0.448 & 0.351 & 2.431 \\
    \midrule
    TG-PFT~\cite{luo2026ptgpft} & \textbf{0.807}\textsubscript{$\pm$0.001} & \textbf{0.737}\textsubscript{$\pm$0.001} & \textbf{0.153}\textsubscript{$\pm$0.003} & \textbf{0.750}\textsubscript{$\pm$0.001} & \textbf{0.760}\textsubscript{$\pm$0.001} & \textbf{0.219}\textsubscript{$\pm$0.004} & \textbf{0.961}\textsubscript{$\pm$0.001} & \textbf{0.930}\textsubscript{$\pm$0.001} & \textbf{0.365}\textsubscript{$\pm$0.006} \\
    \bottomrule
  \end{tabular*}
\end{table*}

\begin{figure*}[t]
  \centering
  \includegraphics[width=\textwidth]{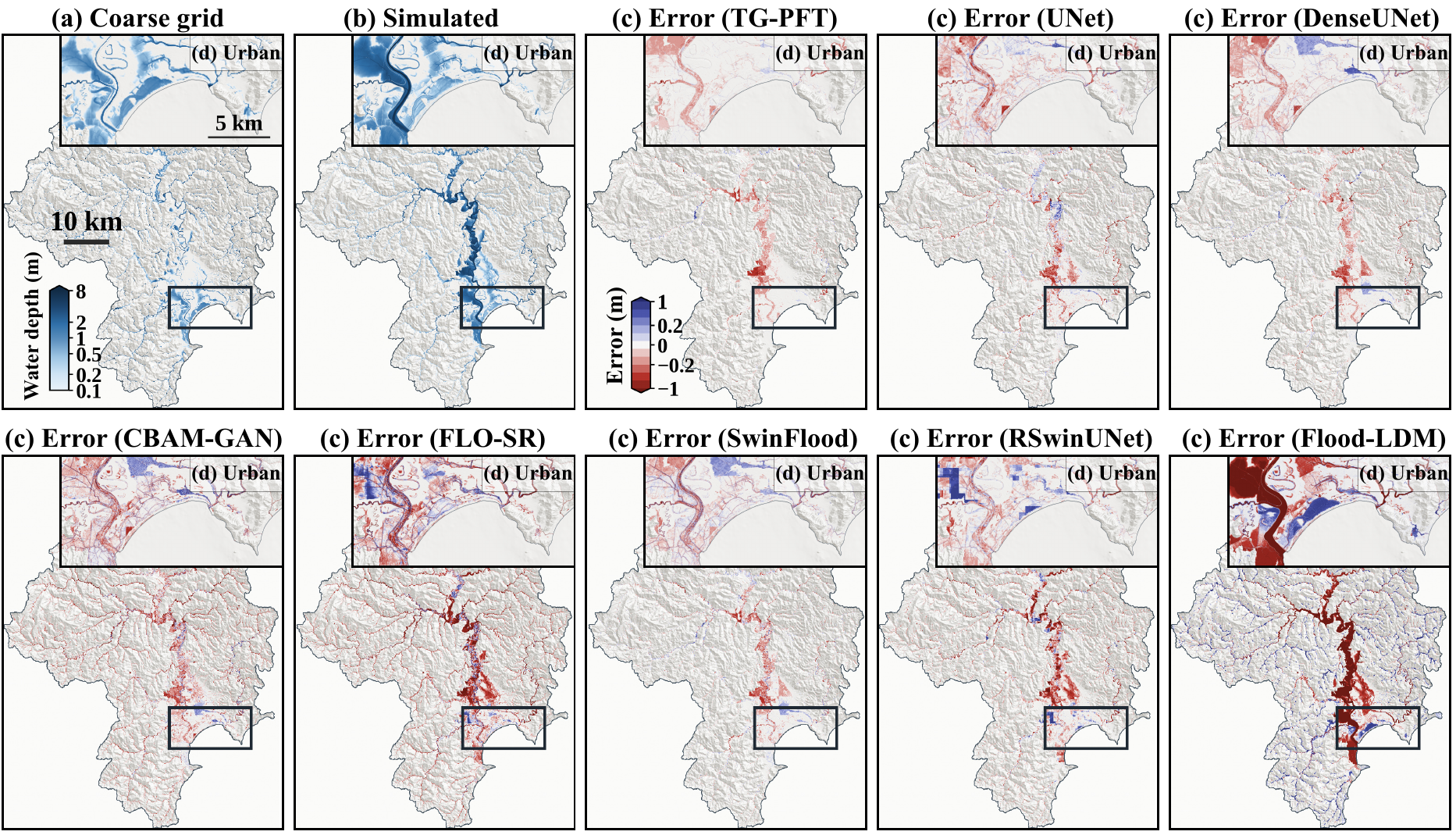}
  \caption{
  Flood maps and error maps of the water depth on the 100-year Return Period test set at 28~h, the peak of the flood.
  (a) Coarse-grid flood map $\mathbf{X}_\mathrm{c}$ at 64~m.
  (b) Simulated fine-grid flood map $\mathbf{Y}$ at 8~m.
  (c) Error maps $\hat{\mathbf{Y}} - \mathbf{Y}$ of TG-PFT and the seven existing flood map downscaling models.
  (d) Urban window, marked by the black box and enlarged at the upper right of each map.
  The valley and floodplain windows are shown in \cref{fig:supp_benchmark_maps,fig:supp_benchmark_errors} of the supplementary material.
  For clarity, cells with an absolute error below 0.05~m are not drawn.
  }
  \label{fig:benchmark_maps}
\end{figure*}

\section{Preliminaries}
\label{sec:Preliminaries}

\paragraph{Problem formulation.}
A hydrodynamic model first simulates the flood on a coarse grid and produces a coarse-grid flood map of each flood variable at each output time step.
Flood variables include the water depth and the two horizontal components of the flow velocity.
A coarse-grid flood map of $h \times w$ cells can be viewed as a single-channel image, with one pixel per grid cell.
Given a coarse-grid flood map $\mathbf{X}_\mathrm{c} \in \mathbb{R}^{1 \times h \times w}$ of one flood variable at one output time step and fine-grid topographic features $\mathbf{X}_\mathrm{f} \in \mathbb{R}^{C_\mathrm{f} \times H \times W}$, a flood map downscaling model $f_{\theta}$ then predicts the fine-grid flood map $\hat{\mathbf{Y}} \in \mathbb{R}^{1 \times H \times W}$ of the same flood variable and time step (\cref{fig:teaser}a),
\begin{equation}
\begin{gathered}
    \hat{\mathbf{Y}} = f_{\theta}\!\left(\mathbf{X}_\mathrm{c}, \mathbf{X}_\mathrm{f}\right), \\
    \theta^{*} = \operatorname*{arg\,min}_{\theta}\, \mathbb{E}_{(\mathbf{X}_\mathrm{c}, \mathbf{X}_\mathrm{f}, \mathbf{Y})}\!\left[\mathcal{L}\!\left(f_{\theta}\!\left(\mathbf{X}_\mathrm{c}, \mathbf{X}_\mathrm{f}\right), \mathbf{Y}\right)\right],
\end{gathered}
\label{eq:formulation}
\end{equation}
where $\theta$ denotes the model parameters, $\mathcal{L}$ the loss function, and $\mathbf{Y}$ the target fine-grid flood map simulated by the hydrodynamic model on the fine grid.
The downscaling factor $s$ is the ratio of the coarse-grid resolution to the fine-grid resolution, with $H = sh$ and $W = sw$.
In guided super-resolution, $\mathbf{X}_\mathrm{c}$ is the low-resolution image, $\mathbf{X}_\mathrm{f}$ the guidance image, $\mathbf{Y}$ the high-resolution target image, and $s$ the scale factor.
The coarse-grid flood map $\mathbf{X}_\mathrm{c}$, however, is a different hydrodynamic solution from $\mathbf{Y}$ rather than a degraded version of it~\cite{luo2026ptgpft}.

\paragraph{Benchmark.}
All experiments are conducted on the public benchmark of \citet{luo2026ptgpft}, which consists of paired coarse- and fine-grid flood maps simulated by a physically based hydrodynamic model, BG-Flood~\cite{bosserelle2022bg}, in the Waipaoa, Waimat\={a}, and Taruheru catchments of the Gisborne region, New Zealand, hereafter the Gisborne catchments (\cref{fig:supp_location} of the supplementary material).
The benchmark contains 24 flood scenarios forced by design rainfall and by a mean high water spring tide.
The design rainfall of the 18 scenarios used for training and validation combines return periods of $\{2, 5, 10, 20, 50, 100, 200, 500, 1000\}$ years with durations of $\{6, 48\}$~h, and that of the 6 used for testing has return periods of $\{2, 5, 10, 50, 100, 1000\}$ years and a duration of 42~h.
The fine grid has a resolution of 8~m, and coarse grids at resolutions of 16, 32, 64, and 128~m correspond to $s = 2$, 4, 8, and 16.
At each downscaling factor, one dataset $\mathcal{D}_s$ is built from the 18 training and validation scenarios.
Each of the 6 test scenarios provides one test set at each downscaling factor, named by the return period of the design rainfall and the factor, for example, the 100-year Return Period test set at $s = 8$.
The benchmark also includes Ex-Tropical Cyclone Gabrielle, a historical event of February 2023, as a further test set.

The flood maps and the fine-grid topographic features are divided into non-overlapping patches, which span $64 \times 64$ cells on the coarse grid and $64s \times 64s$ cells on the fine grid.
Each sample holds $\mathbf{X}_\mathrm{c}$, $\mathbf{X}_\mathrm{f}$, and $\mathbf{Y}$ within one patch at one output time step.
The fine-grid topographic features $\mathbf{X}_\mathrm{f}$ are the DEM, the roughness length, the slope, the sine and the cosine of the aspect, and the TWI, together with a binary mask of the area of interest (AOI), giving $C_\mathrm{f} = 7$ channels.
The AOI covers the Gisborne catchments, within which the models are trained and evaluated.
In each $\mathcal{D}_s$, the patches are randomly divided into a training split of 80\% and a validation split of 20\%.
Visualizations of the fine-grid topographic features and further details of $\mathcal{D}_s$ are given in \cref{sec:supp_data}.

\paragraph{TG-PFT.}
We study topographic guidance with TG-PFT~\cite{luo2026ptgpft}, which outperforms the seven existing flood map downscaling models in \cref{tab:benchmark}.
For the water depth, TG-PFT stacks $\mathbf{X}_\mathrm{c}$ with two coarse-grid auxiliary variables, the water surface elevation and the DEM, to form its coarse-grid input.
As shown in \cref{fig:teaser}a, TG-PFT consists of the three modules of SwinIR~\cite{liang2021swinir}: shallow feature extraction, deep feature extraction, and upsampling.
The deep feature extraction module is built on PFT~\cite{long2025progressive}.

Unlike SwinIR and PFT, TG-PFT introduces multi-scale topographic guidance.
Its topography encoder and upsampling module each consist of $n = \log_2 s$ blocks, which halve and double the height and width, respectively, and the encoder extracts one feature map from $\mathbf{X}_\mathrm{f}$ at each of the $n + 1$ scales from the fine to the coarse grid.
The feature map on the coarse grid is concatenated with the features of the coarse-grid input and fused by a convolution in the shallow feature extraction module.
Each of the other $n$ feature maps is concatenated with the upsampled features of the same scale in one of the upsampling blocks and fused by two convolutions.
Through a global residual connection, the model learns the difference between $\mathbf{Y}$ and the bicubic interpolation of $\mathbf{X}_\mathrm{c}$.

TG-PFT is trained with $\mathcal{L} = \mathcal{L}_\mathrm{reg} + \lambda\,\mathcal{L}_\mathrm{ord}$ as the loss in \cref{eq:formulation}, where $\mathcal{L}_\mathrm{reg}$ is the mean absolute error within the AOI, $\mathcal{L}_\mathrm{ord}$ an ordinal classification term that classifies each cell into levels of flooding severity, and $\lambda$ the weight of $\mathcal{L}_\mathrm{ord}$.
The architecture details of TG-PFT and the two loss terms are given in \cref{sec:supp_tgpft} of the supplementary material.

\paragraph{Training and evaluation.}
All experiments use the water depth as the flood variable and follow the same protocol for training and evaluation.
Unless stated otherwise, each model is trained with the training settings and the loss function of TG-PFT~\cite{luo2026ptgpft} and the same random seed, the downscaling factor is $s = 8$, and the evaluation sets are the 100-year Return Period test set and the validation split.

The predicted fine-grid flood maps $\hat{\mathbf{Y}}$ are evaluated against $\mathbf{Y}$ with eight metrics: the root mean square error (RMSE), the Nash-Sutcliffe efficiency (NSE)~\cite{nash1970river}, the Pearson correlation coefficient $\rho$~\cite{pearson1896vii}, the precision, the recall, the critical success index (CSI)~\cite{schaefer1990critical}, the peak signal-to-noise ratio (PSNR), and the structural similarity index (SSIM)~\cite{wang2004image}.
Lower values of the RMSE and higher values of the other seven metrics indicate better performance.
As in \citet{he2023deep}, the water depth in meters is divided into four levels of flooding severity, non-flooding $[0, 0.1)$, slight flooding $[0.1, 0.5)$, severe flooding $[0.5, 1.0)$, and extreme flooding $[1.0, \infty)$.
The precision, the recall, and the CSI treat a cell as dry at the non-flooding level and as flooded at the other three.
These three metrics show whether flooding is missed or falsely predicted and are the most relevant to flood warning and emergency response.
For comparison, the bicubic interpolation of $\mathbf{X}_\mathrm{c}$ onto the fine grid is evaluated with the same metrics.
The training settings, the metric equations, and the evaluation within each level of flooding severity are given in \cref{sec:supp_protocol} of the supplementary material.

\section{Experiments}
\label{sec:Experiments}

\subsection{Comparison of flood map downscaling models}
\label{subsec:Comparisonoffloodmapdownscalingmodels}

\paragraph{Experimental setup.}
We compare TG-PFT~\cite{luo2026ptgpft} with DenseUNet~\cite{song2025rapid}, RSwinUNet~\cite{song2026enhancing}, FLO-SR~\cite{choi2025flo}, CBAM-GAN~\cite{shen2026attention}, and Flood-LDM~\cite{neo2026flood}, to our knowledge, all the published deep learning models for flood map downscaling with released code, and with UNet~\cite{he2023deep} and SwinFlood~\cite{song2025swinflood} as re-implemented by \citet{luo2026ptgpft}.
Each model keeps its own architecture and loss function and is trained with the same settings.
All models except FLO-SR and CBAM-GAN, which use only $\mathbf{X}_\mathrm{c}$ by design, take the same inputs as TG-PFT.
Flood-LDM, the only probabilistic model, keeps its own training and diffusion settings and is run as its pixel-space variant, since the code for training its variational autoencoders is not released.
The implementation of each model is given in \cref{sec:supp_models} of the supplementary material.

\paragraph{Results.}
\Cref{tab:benchmark} shows that TG-PFT outperforms all seven existing flood map downscaling models in every metric.
The margin of TG-PFT is largest in the precision and the recall at slight and severe flooding and in the RMSE at extreme flooding.
Notably, in the upper part of \cref{tab:benchmark}, FLO-SR and CBAM-GAN, which do not use the fine-grid topography, perform worse than the other deterministic models in every metric except the precision.
The same findings hold on the validation split, as shown in \cref{tab:supp_benchmark_val} of the supplementary material.

TG-PFT produces the fewest errors of the eight models over the Gisborne catchments and in an urban window (\cref{fig:benchmark_maps}), as well as in a valley window and a floodplain window (\cref{fig:supp_benchmark_maps,fig:supp_benchmark_errors}).
It also has the highest CSI and the lowest RMSE in all three windows, as shown in \cref{tab:supp_benchmark_windows}.

\subsection{What does topographic guidance contribute to flood map downscaling, and how?}
\label{subsec:Q1}

\paragraph{Experimental setup.}
Topographic guidance is provided by the fine-grid topographic features $\mathbf{X}_\mathrm{f}$.
Following \citet{hooker2019benchmark}, we first measure the contribution of each fine-grid topographic feature and each coarse-grid auxiliary variable by removing the DEM, the roughness length, the slope, the aspect, or the TWI from $\mathbf{X}_\mathrm{f}$, or the water surface elevation or the DEM from the coarse-grid input, and retraining TG-PFT.
We also retrain a model with the DEM as its only fine-grid topographic feature and one without topographic guidance, \ie, without the topography encoder and $\mathbf{X}_\mathrm{f}$.

We then evaluate TG-PFT with a perturbed $\mathbf{X}_\mathrm{f}$ during inference, without retraining.
We replace each feature in turn by its mean over the training split, as an uninformative value~\cite{hooker2019benchmark}.
Furthermore, the fine-grid topography is corrupted by noise, misalignment, or a lower resolution~\cite{hendrycks2019benchmarking,dong2023benchmarking}.
Gaussian noise with a standard deviation of 0.1, 0.25, 0.5, or 1~m is added to the DEM, and the DEM-derived features, \ie, the slope, the aspect, and the TWI, are recomputed from the noisy DEM.
To isolate the effect of the noisy DEM, we also add the same noise of 0.5~m to the DEM without recomputing the DEM-derived features.
For misalignment, all fine-grid topographic features are shifted by 1, 2, or 4 cells (8, 16, or 32~m) to the north or to the east, while the AOI mask stays in place.
For a lower resolution, the DEM is averaged over blocks of 16, 32, or 64~m and interpolated bilinearly back to 8~m, and the DEM-derived features are recomputed from the smoothed DEM.

\begin{table}[t]
  \centering
  \small
  \setlength{\tabcolsep}{3pt}
  \caption{
  Performance of TG-PFT retrained without each fine-grid topographic feature, with the DEM only, or without topographic guidance on the 100-year Return Period test set at $s = 8$.
  w/o means without.
  Results style: \textbf{best}, \underline{second best}.
  }
  \label{tab:q1_retrained}
  \begin{tabular*}{\columnwidth}{@{\extracolsep{\fill}}lccccc@{}}
    \toprule
    Model & RMSE & NSE & CSI & PSNR & SSIM \\
    \midrule
    TG-PFT & \textbf{0.062} & \textbf{0.982} & \textbf{0.903} & \textbf{50.82} & \textbf{0.996} \\
    w/o DEM & 0.070 & 0.977 & 0.889 & 49.76 & \underline{0.995} \\
    w/o roughness length & 0.070 & \underline{0.978} & 0.888 & 49.86 & \underline{0.995} \\
    w/o slope & 0.075 & 0.974 & 0.881 & 49.15 & 0.994 \\
    w/o aspect & 0.080 & 0.971 & 0.875 & 48.68 & 0.994 \\
    w/o TWI & 0.071 & 0.977 & 0.885 & 49.63 & \underline{0.995} \\
    \midrule
    DEM only & \underline{0.069} & \underline{0.978} & \underline{0.893} & \underline{49.95} & \textbf{0.996} \\
    w/o topographic guidance & 0.115 & 0.939 & 0.807 & 45.47 & 0.988 \\
    \bottomrule
  \end{tabular*}
\end{table}

\begin{table}[t]
  \centering
  \small
  \setlength{\tabcolsep}{4pt}
  \caption{
  Performance of TG-PFT with perturbed fine-grid topographic features during inference on the 100-year Return Period test set at $s = 8$.
  }
  \label{tab:q1_inference}
  \begin{tabular*}{\columnwidth}{@{\extracolsep{\fill}}lccccc@{}}
    \toprule
    Input & RMSE & NSE & CSI & PSNR & SSIM \\
    \midrule
    TG-PFT & 0.062 & 0.982 & 0.903 & 50.82 & 0.996 \\
    \multicolumn{6}{@{}l}{Replaced by the mean} \\
    \quad DEM & 0.089 & 0.963 & 0.873 & 47.69 & 0.994 \\
    \quad Roughness length & 0.112 & 0.942 & 0.801 & 45.69 & 0.990 \\
    \quad Slope & 0.408 & 0.238 & 0.286 & 34.50 & 0.962 \\
    \quad Aspect & 0.313 & 0.551 & 0.597 & 36.79 & 0.967 \\
    \quad TWI & 0.331 & 0.498 & 0.495 & 36.31 & 0.968 \\
    \multicolumn{6}{@{}l}{Noisy DEM, standard deviation (m)} \\
    \quad 0.1 & 0.076 & 0.974 & 0.855 & 49.09 & 0.994 \\
    \quad 0.5 & 0.171 & 0.866 & 0.675 & 42.04 & 0.982 \\
    \quad 1 & 0.248 & 0.718 & 0.523 & 38.81 & 0.970 \\
    \quad 0.5, not recomputed & 0.062 & 0.982 & 0.903 & 50.82 & 0.996 \\
    \multicolumn{6}{@{}l}{Shifted to the north (m)} \\
    \quad 8 & 0.156 & 0.889 & 0.778 & 42.86 & 0.985 \\
    \quad 16 & 0.225 & 0.769 & 0.682 & 39.68 & 0.975 \\
    \quad 32 & 0.308 & 0.565 & 0.585 & 36.94 & 0.964 \\
    \multicolumn{6}{@{}l}{Lower resolution, block size (m)} \\
    \quad 16 & 0.115 & 0.939 & 0.809 & 45.47 & 0.989 \\
    \quad 32 & 0.197 & 0.823 & 0.683 & 40.83 & 0.977 \\
    \quad 64 & 0.307 & 0.567 & 0.552 & 36.95 & 0.963 \\
    \bottomrule
  \end{tabular*}
\end{table}

\paragraph{Results.}
In \cref{tab:q1_retrained}, removing any fine-grid topographic feature or using the DEM alone only slightly decreases the performance, and so does removing either coarse-grid auxiliary variable, as shown in \cref{tab:supp_q1_retrained_test} of the supplementary material.
The model without topographic guidance performs considerably worse, especially in the precision and the recall at slight and severe flooding and in the RMSE at extreme flooding, as shown in \cref{tab:supp_q1_retrained_test}.
This pattern matches the margin of TG-PFT in \cref{tab:benchmark}.

In \cref{tab:q1_inference} and \cref{tab:supp_q1_inference_test}, TG-PFT performs only slightly worse with the DEM replaced by the mean, considerably worse with the roughness length replaced, and far worse with any DEM-derived feature replaced.
It also performs worse as the noise, the shift, or the block size increases.
In contrast, adding the noise of 0.5~m to the DEM without recomputing the DEM-derived features does not noticeably affect the performance.
The findings of \cref{tab:q1_retrained,tab:q1_inference} also apply to the validation split, as reported in \cref{tab:supp_q1_retrained_val,tab:supp_q1_inference_val}.

Therefore, the contribution of topographic guidance to flood map downscaling mainly manifests in the classification of small water depths (slight and severe flooding) and the prediction of large ones (extreme flooding).
A model retrained with the DEM can retain most of the improvement from topographic guidance.
By contrast, perturbing the DEM-derived features during inference lowers the performance far more than perturbing the DEM itself.
This finding is consistent with the simplicity bias of neural networks, which can rely exclusively on the simplest feature even when more complex features are also predictive~\cite{shah2020pitfalls}.
TG-PFT thus relies mainly on the simpler DEM-derived features and, when they are unavailable, on the more complex but more informative DEM.

\begin{table}[t]
  \centering
  \small
  \setlength{\tabcolsep}{3pt}
  \caption{
  Performance of TG-PFT with the fine-grid topography fused at fewer scales or not at all on the 100-year Return Period test set at $s = 8$.
  The model w/o topographic guidance is that of \cref{tab:q1_retrained}.
  Results style: \textbf{best}, \underline{second best}.
  }
  \label{tab:q2_fusion}
  \begin{tabular*}{\columnwidth}{@{\extracolsep{\fill}}lccccc@{}}
    \toprule
    Model & RMSE & NSE & CSI & PSNR & SSIM \\
    \midrule
    TG-PFT & \textbf{0.062} & \textbf{0.982} & \textbf{0.903} & \textbf{50.82} & \textbf{0.996} \\
    \multicolumn{6}{@{}l}{Fine-grid topography fused only at} \\
    \quad Coarse and fine scales & \underline{0.073} & \underline{0.976} & \underline{0.884} & \underline{49.43} & \underline{0.995} \\
    \quad Coarse scale & 0.079 & 0.971 & 0.874 & 48.76 & 0.994 \\
    \midrule
    w/o topographic guidance & 0.115 & 0.939 & 0.807 & 45.47 & 0.988 \\
    \bottomrule
  \end{tabular*}
\end{table}

\begin{table}[t]
  \centering
  \small
  \setlength{\tabcolsep}{4pt}
  \caption{
  Performance of TG-PFT, TG-SAT, PFT, and SAT on the 100-year Return Period test set at $s = 8$.
  PFT and SAT are TG-PFT and TG-SAT with the fine-grid topography fused only at the scale of the coarse grid and without the global residual connection.
  Results style: \textbf{best}, \underline{second best}.
  }
  \label{tab:q2_body}
  \begin{tabular*}{\columnwidth}{@{\extracolsep{\fill}}lccccc@{}}
    \toprule
    Model & RMSE & NSE & CSI & PSNR & SSIM \\
    \midrule
    TG-PFT & \textbf{0.062} & \textbf{0.982} & \textbf{0.903} & \textbf{50.82} & \textbf{0.996} \\
    PFT & 0.094 & 0.959 & 0.848 & 47.22 & 0.992 \\
    \midrule
    TG-SAT & \underline{0.075} & \underline{0.974} & \underline{0.880} & \underline{49.22} & \underline{0.994} \\
    SAT & 0.104 & 0.951 & 0.832 & 46.40 & 0.990 \\
    \bottomrule
  \end{tabular*}
\end{table}

\begin{table}[t]
  \centering
  \small
  \setlength{\tabcolsep}{4pt}
  \caption{
  Performance of TG-PFT on the 100-year Return Period test set at different downscaling factors $s$ with the fine-grid patch fixed at $512 \times 512$ cells.
  Coarse scale only means that the fine-grid topography is fused only at the scale of the coarse grid.
  Results style: \textbf{best} in each group.
  }
  \label{tab:q2_patch}
  \begin{tabular*}{\columnwidth}{@{\extracolsep{\fill}}lccccc@{}}
    \toprule
    $s$ & RMSE & NSE & CSI & PSNR & SSIM \\
    \midrule
    \rlap{Fine-grid patch of $512 \times 512$ cells} & & & & & \\
    \quad 4 & \textbf{0.048} & \textbf{0.990} & \textbf{0.927} & \textbf{53.13} & \textbf{0.998} \\
    \quad 8 & 0.062 & 0.982 & 0.903 & 50.82 & 0.996 \\
    \quad 16 & 0.070 & 0.977 & 0.890 & 49.77 & 0.995 \\
    \midrule
    \rlap{Fine-grid patch of $512 \times 512$ cells, coarse scale only} & & & & & \\
    \quad 4 & \textbf{0.055} & \textbf{0.986} & \textbf{0.915} & \textbf{51.94} & \textbf{0.997} \\
    \quad 8 & 0.079 & 0.971 & 0.874 & 48.76 & 0.994 \\
    \quad 16 & 0.112 & 0.943 & 0.823 & 45.75 & 0.990 \\
    \bottomrule
  \end{tabular*}
\end{table}

\subsection{How should the fine-grid topography be exploited as guidance in flood map downscaling?}
\label{subsec:Q2}

\paragraph{Experimental setup.}
At $s = 8$, TG-PFT fuses the fine-grid topography at all four scales from the coarse to the fine grid (\cref{fig:teaser}a).
We first retrain TG-PFT with the fine-grid topography fused only at the scales of the coarse and the fine grid or only at the scale of the coarse grid.
The latter fuses the fine-grid topography at a single scale, as most existing flood map downscaling models do (\cref{sec:RelatedWork}).

We then replace PFT in the deep feature extraction module of TG-PFT with SAT~\cite{tran2026sat}, a single-image super-resolution model that outperforms PFT.
The resulting model, TG-SAT, has the same numbers of blocks, layers, channels, and attention heads as TG-PFT.
Following \citet{luo2026ptgpft}, we also train TG-PFT and TG-SAT with the fine-grid topography fused only at the scale of the coarse grid and without the global residual connection, and refer to them as PFT and SAT.
The implementation of these models is given in \cref{sec:supp_models} of the supplementary material.

From $s = 2$ to 16, the number of scales at which TG-PFT fuses the fine-grid topography increases from two to five (\cref{sec:Preliminaries}).
In the benchmark, the fine-grid patch also increases in size from $128 \times 128$ to $1024 \times 1024$ cells, as the coarse-grid patch spans $64 \times 64$ cells at every $s$.
We first train TG-PFT at $s = 2$, 4, 8, and 16 on these patches, as in \citet{luo2026ptgpft}.
We then fix the fine-grid patch at $512 \times 512$ cells, its size at $s = 8$, and retrain TG-PFT at $s = 4$ and 16 with the fine-grid topography fused at all scales or only at the scale of the coarse grid.
At $s = 2$, this fine-grid patch would correspond to $256 \times 256$ coarse-grid cells, which would make the computational cost of the window attention in the deep feature extraction module 16 times that at $s = 8$~\cite{liu2021swin}, so these experiments exclude $s = 2$.

\paragraph{Results.}
In \cref{tab:q2_fusion}, fusing the fine-grid topography at fewer scales lowers the performance in every metric.
The model with the fine-grid topography fused only at the scale of the coarse grid still performs considerably better than the one without topographic guidance.
TG-PFT performs best in every metric of \cref{tab:q2_body}, and TG-SAT outperforms SAT.

With the fine-grid patch fixed at $512 \times 512$ cells in \cref{tab:q2_patch}, the performance of TG-PFT decreases as $s$ increases, and the decrease is steeper with the fine-grid topography fused only at the scale of the coarse grid.
With the coarse-grid patch fixed at $64 \times 64$ cells instead, TG-PFT performs best at $s = 16$ in \cref{tab:supp_q2_patch_test} of the supplementary material, as in \citet{luo2026ptgpft}.
In \cref{tab:supp_q2_fusion_test,tab:supp_q2_body_test,tab:supp_q2_patch_test}, fusing the fine-grid topography at fewer scales mainly lowers the precision and the recall at slight and severe flooding and raises the RMSE at extreme flooding, as in \cref{tab:benchmark,tab:supp_q1_retrained_test}.
On the validation split, the findings of \cref{tab:q2_fusion,tab:q2_body,tab:q2_patch} remain the same, as given in \cref{tab:supp_q2_fusion_val,tab:supp_q2_body_val,tab:supp_q2_patch_val}.

Accordingly, the fine-grid topography should be exploited by fusing it at every scale from the coarse to the fine grid to provide better guidance.
Multi-scale fusion, which guided super-resolution developed for observations~\cite{hui2016depth,zhong2023guided}, also suits the fine-grid topography, a physical control on the flood.
The improvement from multi-scale topographic guidance is not limited to PFT and also holds for SAT.
The advance of SAT over PFT in single-image super-resolution, however, does not carry over to flood map downscaling.
With the fine-grid patch fixed, the task becomes easier as $s$ decreases, and TG-PFT performs better, in line with other studies on flood map downscaling~\cite{he2023deep,yin2024fast,song2025rapid,song2025swinflood,song2026enhancing} and image super-resolution~\cite{liang2021swinir,long2025progressive,tran2026sat}.
At a larger $s$, where the task is harder, the improvement from multi-scale topographic guidance is more pronounced.

\begin{table}[t]
  \centering
  \small
  \setlength{\tabcolsep}{3pt}
  \caption{
  Performance of TG-PFT and, in brackets, of the model w/o topographic guidance from \cref{tab:q1_retrained} under rainfall outside the training distribution in the Gisborne catchments at $s = 8$.
  $^\dagger$Training and validation scenario.
  }
  \label{tab:q3_flood}
  \begin{tabular*}{\columnwidth}{@{\extracolsep{\fill}}lccc@{}}
    \toprule
     & \multicolumn{3}{c}{TG-PFT (w/o topographic guidance)} \\
    \cmidrule(l){2-4}
    Rainfall & RMSE & NSE & CSI \\
    \midrule
    \rlap{1000-year Return Period, 48-h rainfall multiplied by} & & & \\
    \quad $\times$1$^\dagger$ & 0.057 (0.123) & 0.990 (0.952) & 0.925 (0.821) \\
    \quad $\times$1.5 & 0.123 (0.184) & 0.968 (0.927) & 0.891 (0.798) \\
    \quad $\times$3 & 0.262 (0.329) & 0.923 (0.878) & 0.860 (0.775) \\
    \midrule
    \rlap{100-year Return Period, 48-h rainfall} & & & \\
    \quad One peak$^\dagger$ & 0.051 (0.108) & 0.988 (0.947) & 0.922 (0.816) \\
    \quad Two peaks, 1:1 & 0.146 (0.173) & 0.890 (0.846) & 0.828 (0.739) \\
    \quad Two peaks, 2:1 & 0.150 (0.178) & 0.896 (0.853) & 0.819 (0.734) \\
    \midrule
    Cyclone Gabrielle & 0.154 (0.177) & 0.804 (0.740) & 0.766 (0.700) \\
    \bottomrule
  \end{tabular*}
\end{table}

\subsection{Does topographic guidance improve out-of-distribution generalization and cross-catchment transferability in flood map downscaling?}
\label{subsec:Q3}

\paragraph{Experimental setup.}
Following \citet{hendrycks2021many}, we evaluate the out-of-distribution generalization of TG-PFT and of the model without topographic guidance from \cref{tab:q1_retrained} to heavier rainfall, unseen rainfall patterns, and a historical event, Cyclone Gabrielle, in the Gisborne catchments, as well as to an unseen catchment.
For the heavier rainfall, the design rainfall of the 1000-year Return Period, 48-h training and validation scenario is multiplied by 1.25, 1.5, 2, and 3.
For the unseen rainfall patterns, the total rainfall depth of the 100-year Return Period, 48-h training and validation scenario is redistributed between two peaks in ratios of 1:1 and 2:1.
Following \citet{kornblith2019better}, we further measure the cross-catchment transferability of both models by full-parameter fine-tuning and by training from scratch on a small dataset of the unseen catchment.

\begin{table}[t]
  \centering
  \small
  \setlength{\tabcolsep}{3pt}
  \caption{
  Performance of TG-PFT and, in brackets, of the model w/o topographic guidance in the P\={o}rangahau catchment at $s = 8$.
  Zero-shot means trained in the Gisborne catchments and applied to this catchment without fine-tuning.
  }
  \label{tab:q3_catchment}
  \begin{tabular*}{\columnwidth}{@{\extracolsep{\fill}}lccc@{}}
    \toprule
     & \multicolumn{3}{c}{TG-PFT (w/o topographic guidance)} \\
    \cmidrule(l){2-4}
    Training & RMSE & NSE & CSI \\
    \midrule
    \rlap{100-year Return Period test set} & & & \\
    \quad Zero-shot & 0.173 (0.274) & 0.766 (0.411) & 0.559 (0.340) \\
    \quad Fine-tuned & 0.057 (0.114) & 0.974 (0.897) & 0.848 (0.678) \\
    \quad From scratch & 0.062 (0.105) & 0.970 (0.913) & 0.840 (0.721) \\
    \midrule
    \rlap{Cyclone Gabrielle} & & & \\
    \quad Zero-shot & 0.197 (0.240) & 0.524 (0.294) & 0.517 (0.329) \\
    \quad Fine-tuned & 0.119 (0.142) & 0.827 (0.754) & 0.745 (0.623) \\
    \quad From scratch & 0.118 (0.144) & 0.829 (0.748) & 0.749 (0.661) \\
    \bottomrule
  \end{tabular*}
\end{table}

The unseen catchment is the P\={o}rangahau catchment in Hawke's Bay, New Zealand (\cref{fig:supp_location} of the supplementary material).
The small dataset of this catchment is built as in the benchmark from 6 flood scenarios with return periods of $\{2, 100, 1000\}$ years and durations of $\{6, 48\}$~h.
The test sets of this catchment are a 100-year, 42-h scenario and Cyclone Gabrielle.
The construction of the multiplied and redistributed rainfall, the dataset of the P\={o}rangahau catchment, and the settings of the fine-tuning and the training from scratch are given in \cref{sec:supp_beyond,sec:supp_protocol}.

\paragraph{Results.}
\Cref{tab:q3_flood} indicates that TG-PFT outperforms the model without topographic guidance under the heavier rainfall, the unseen rainfall patterns, and Cyclone Gabrielle.
This also holds for the rainfall multiplied by 1.25 and 2 and for the 1000-year Return Period test set, as shown in \cref{tab:supp_q3_magnitude,tab:supp_q3_magnitude_levels,tab:supp_q3_pattern,tab:supp_q3_gabrielle} of the supplementary material.

In \cref{tab:q3_catchment}, TG-PFT also performs better than the model without topographic guidance on both test sets, in each of the zero-shot, fine-tuned, and from-scratch settings.
The complete results, including the validation split of the P\={o}rangahau catchment, are given in \cref{tab:supp_q3_catchment,tab:supp_q3_catchment_levels}.

Overall, topographic guidance improves both out-of-distribution generalization and cross-catchment transferability in flood map downscaling.
The zero-shot performance is far below that of the fine-tuned and from-scratch models.
Compared with training from scratch, fine-tuning brings no clear performance gain but converges faster (\cref{fig:supp_convergence}), as \citet{kornblith2019better} also observed on the Stanford Cars and FGVC Aircraft datasets.
These three settings are further discussed in \cref{sec:supp_pretraining}.

\section{Conclusion}
\label{sec:Conclusion}
In this paper, we studied topographic guidance with TG-PFT, the strongest open-source flood map downscaling model in our comparison.
Using the DEM alone retains most of the improvement from topographic guidance, yet TG-PFT relies mainly on the simpler DEM-derived features when they are available.
Multi-scale topographic guidance outperforms single-scale fusion, especially at large downscaling factors.
Topographic guidance also improves out-of-distribution generalization and cross-catchment transferability.
Future work should address the main limitations of this study, discussed in \cref{sec:supp_limitations} of the supplementary material, by extending the experiments to more catchments and further exploring the pre-training and fine-tuning paradigm for flood map downscaling.

\section*{LLM Usage Statement}
We used Claude Opus 5.5 to check the code for bugs and to polish the writing.
The authors reviewed the literature, designed and conducted all experiments, double-checked all code, analyzed the results, and take full responsibility for the content of this paper.

{
    \small
    \bibliographystyle{ieeenat_fullname}
    \bibliography{main}
}

\clearpage
\raggedbottom
\setcounter{page}{1}
\twocolumn[\centering\Large\textbf{\thetitle}\\\vspace{1.0em}]
\appendix
\etocdepthtag.toc{mtsupp}
\renewcommand{\thepage}{S\arabic{page}}
\setcounter{table}{0}
\setcounter{figure}{0}
\setcounter{equation}{0}
\renewcommand{\thetable}{S\arabic{table}}
\renewcommand{\thefigure}{S\arabic{figure}}
\renewcommand{\theequation}{S\arabic{equation}}
\renewcommand{\theHtable}{S\arabic{table}}
\renewcommand{\theHfigure}{S\arabic{figure}}
\renewcommand{\theHequation}{S\arabic{equation}}

\section*{Supplementary Material}
This supplementary material gives details and additional results that are not included in the main paper due to space limitations.

\hypersetup{linktoc=all}
\makeatletter
\renewcommand{\@tocrmarg}{2.55em plus1fil}
\makeatother
\etocsettagdepth{mtmain}{none}
\etocsettagdepth{mtsupp}{subsection}
\etocsettocstyle{\section*{Contents}}{}
\tableofcontents

\section{Benchmark}
\label{sec:supp_data}

\subsection{Flood simulations}
\label{subsec:supp_simulations}

\begin{figure}[t]
  \centering
  \includegraphics[width=\columnwidth]{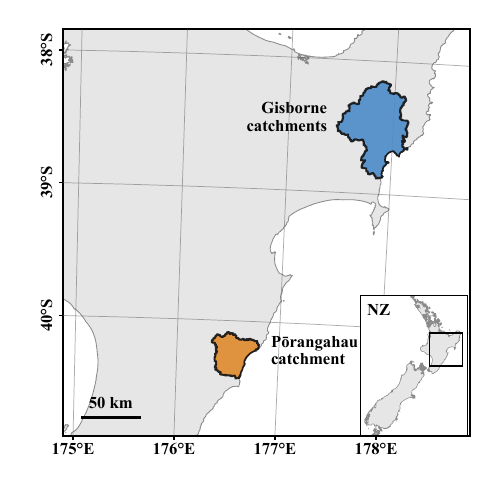}
  \caption{
  Locations of the Gisborne catchments and the P\={o}rangahau catchment on the North Island of New Zealand.
  The inset shows New Zealand, with the extent of the map marked by the black box.
  The map is projected in the New Zealand Transverse Mercator 2000 coordinate system (EPSG:2193).
  }
  \label{fig:supp_location}
\end{figure}

\begin{figure*}[t]
  \centering
  \includegraphics[width=\textwidth]{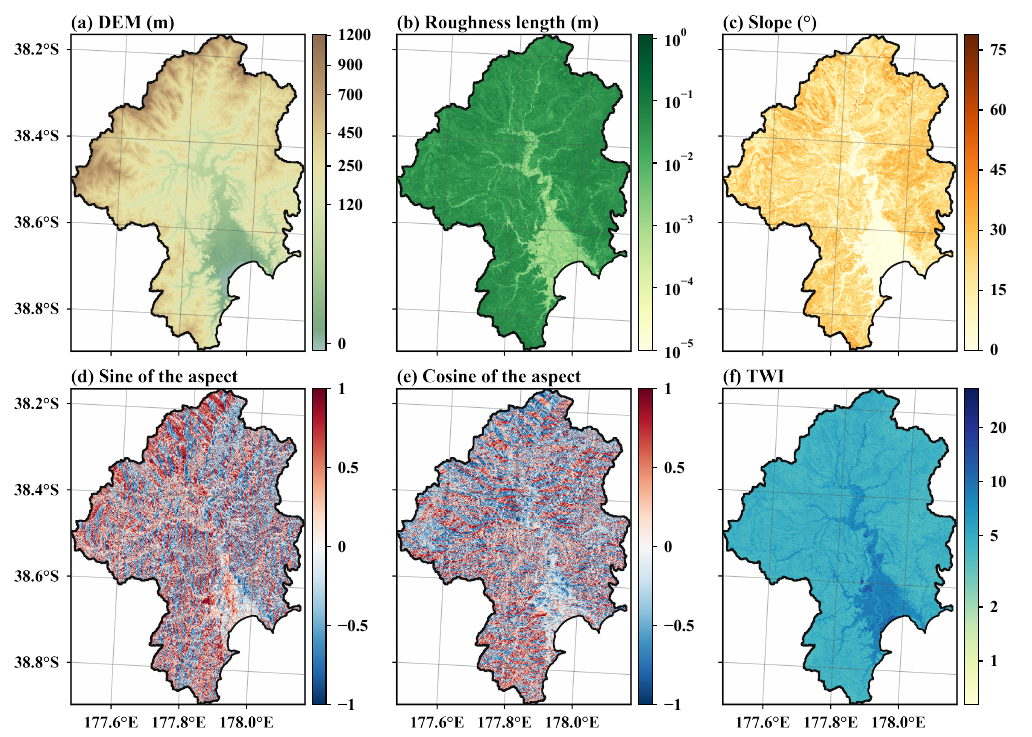}
  \caption{
  Fine-grid topographic features of $\mathbf{X}_\mathrm{f}$ in the Gisborne catchments from the benchmark of \citet{luo2026ptgpft}: (a) DEM, (b) roughness length, (c) slope, (d) sine and (e) cosine of the aspect, and (f) TWI.
  The seventh channel, the AOI mask, marks the Gisborne catchments, outlined in black.
  The color bars span the ranges over the 8~m cells inside the Gisborne catchments: $-6.7$ to 1211.7~m for the DEM, $1\times10^{-5}$ to 1.16~m for the roughness length, 0 to 79.0$^{\circ}$ for the slope, $-1$ to 1 for the sine and the cosine of the aspect, and 0.57 to 32.97 for the TWI.
  The color scale of the DEM is piecewise linear, and those of the roughness length and the TWI are logarithmic.
  The maps are projected in the New Zealand Transverse Mercator 2000 coordinate system (EPSG:2193), and elevations are referenced to the New Zealand Vertical Datum 2016 (EPSG:7839).
  }
  \label{fig:supp_features}
\end{figure*}

\begin{figure*}[t]
  \centering
  \includegraphics[width=\textwidth]{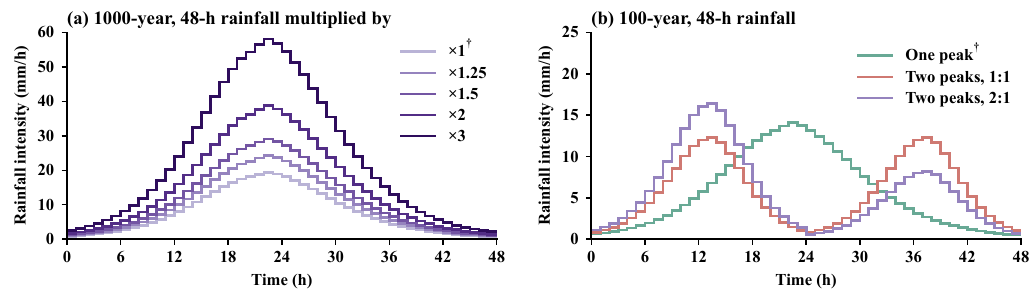}
  \caption{
  Hourly rainfall intensity of the rainfall outside the training distribution in the Gisborne catchments.
  (a) 1000-year Return Period, 48-h design rainfall multiplied by 1.25, 1.5, 2, and 3.
  (b) 100-year Return Period, 48-h design rainfall with the total rainfall depth redistributed between two peaks in ratios of 1:1 and 2:1.
  Each step gives the rainfall depth over one hour, averaged over the 1~km rainfall cells with their centers inside the Gisborne catchments.
  In (b), the two-peak rainfalls have the same total rainfall depth in every cell as the 100-year Return Period, 48-h design rainfall with one peak.
  $^\dagger$Training and validation scenario.
  }
  \label{fig:supp_rainfall}
\end{figure*}

The flood maps of the benchmark are simulated by \citet{luo2026ptgpft} in the Gisborne catchments (\cref{fig:supp_location}) with the ManyRivers branch of BG-Flood~\cite{bosserelle2022bg}, version 0.9.
BG-Flood solves the shallow water equations with a finite volume method on a Block Uniform Quadtree mesh.
The flow is computed within a polygon of 3037.6~km$^{2}$ that contains the Gisborne catchments, from their upper reaches to the coast, and extends offshore.
The Gisborne catchments, the area of interest (AOI) of the benchmark, cover 2652.4~km$^{2}$.
The coarse-grid simulations are run on uniform grids at resolutions of 16, 32, 64, and 128~m.
The fine-grid simulation is run on an adaptive grid with a finest resolution of 8~m~\cite{harang2026flood}, and its flood maps are projected onto the fine grid by nearest-neighbor interpolation.
The surface friction is computed from the roughness length of \cref{subsec:supp_features} with the Smart formulation~\cite{smart2004measurement}, which is recommended for shallow flow~\cite{bosserelle2022bg}.

In the flood scenarios, the design rainfall is generated with the High Intensity Rainfall Design System (HIRDS), version 4.2~\cite{carey2018high,harang2026flood}, on a grid of 1~km cells and distributed in time by the asymmetric hyperbolic tangent cumulative hyetograph of HIRDS.
The rainfall is applied as rain-on-grid without infiltration, so the runoff and the river flow are generated within the simulation.
At the seaward boundary, the tide is a time-varying mean high water spring tide from the New Zealand tide model~\cite{esnz_tides}, without storm surge.
Each flood scenario is simulated over 48~h from a cold start, with an output time step of 1~h.
Rain falls only during the first 6, 42, or 48~h, and the flooded area peaks before the end of the simulation.
Every flood simulation covers both the rising limb and the recession of the flood.

Cyclone Gabrielle, the historical event of February 2023, is simulated with the rainfall and storm tide forcings in \citet{pelmard2026regional}.
Its hourly rainfall is estimated on the Virtual Climate Station Network at a resolution of about 500~m~\cite{tait2006thin} and applied as rain-on-grid for the Gisborne catchments.
The storm tide, the tide together with the storm surge, is taken from the EcoConnect environmental forecasting suite~\cite{moore2022ecoconnect}.

\subsection{Fine-grid topographic features}
\label{subsec:supp_features}

\Cref{fig:supp_features} maps the six fine-grid topographic features of $\mathbf{X}_\mathrm{f}$ over the Gisborne catchments.
The digital elevation model (DEM) is hydrologically conditioned, with riverbed elevations measured where surveys exist and estimated elsewhere~\cite{pearson2026nationwide}.
The hydraulic roughness comes from the same source~\cite{pearson2026nationwide} and is given as a roughness length in meters, which BG-Flood also uses to compute the surface friction (\cref{subsec:supp_simulations}).
The slope and the aspect are computed from the DEM by the method of \citet{horn1981hill}.
The aspect, the downslope direction measured clockwise from north, is represented by its sine and cosine.
The topographic wetness index (TWI) is calculated by dividing the upslope contributing area per unit contour length by the tangent of the slope and taking the natural logarithm~\cite{beven1979physically}.
The contributing area is obtained by D8 flow accumulation~\cite{o1984extraction} over the depression-filled DEM~\cite{barnes2014priority}.
The AOI mask, the seventh channel, is one inside the Gisborne catchments and zero outside.

\subsection{Datasets}
\label{subsec:supp_datasets}

Before the datasets are built, randomly distributed flooded cells over steep topography, an artifact of the simulations~\cite{bosserelle2022bg,harang2026flood}, are removed from every flood map as in \citet{luo2026ptgpft}.
For training and validation, only the patches with at least 20\% of their cells inside the AOI are kept.
The test sets keep every patch, so that each flood map can be reassembled for evaluation.
In the dataset $\mathcal{D}_s$ at each downscaling factor $s$, the patches of every flood scenario are divided at random into the training and the validation splits.
$\mathcal{D}_8$ contains 121,644 training samples and 30,420 validation samples, and Table~2 of \citet{luo2026ptgpft} lists the patch sizes and the numbers of samples of all four $\mathcal{D}_s$.

In \cref{subsec:Q2}, two further datasets fix the fine-grid patch at $512 \times 512$ cells, with coarse-grid patches of $128 \times 128$ cells at $s = 4$ and $32 \times 32$ cells at $s = 16$.
Their patches cover the same areas as those of $\mathcal{D}_8$, and the training and the validation splits are copied from $\mathcal{D}_8$ patch by patch.
The three datasets with this fine-grid patch therefore have the same validation split.
In contrast, the validation splits of the four $\mathcal{D}_s$ differ across $s$, because their patches differ in size.

Of the two coarse-grid auxiliary variables, the water surface elevation is simulated on the coarse grid, and the coarse-grid DEM is the 8~m DEM averaged over each coarse-grid cell.
The DEM, the roughness length, the TWI, and the water surface elevation are standardized by z-scores, with the mean and the standard deviation computed over the cells inside the AOI in the training split of each dataset.
The DEM on both grids is standardized with the statistics of the 8~m DEM, and the coarse-grid water surface elevation with those of the simulated fine-grid water surface elevation, so each quantity takes the same scale on the two grids.
For the four $\mathcal{D}_s$, the means and the standard deviations are listed in Table~S1 of \citet{luo2026ptgpft}.
The slope, in degrees, is divided by 90, and the sine and the cosine of the aspect and the AOI mask are left unchanged.
The transformation of the water depth is described together with the loss function in \cref{sec:supp_tgpft}.

\begin{figure*}[t]
  \centering
  \includegraphics[width=\textwidth]{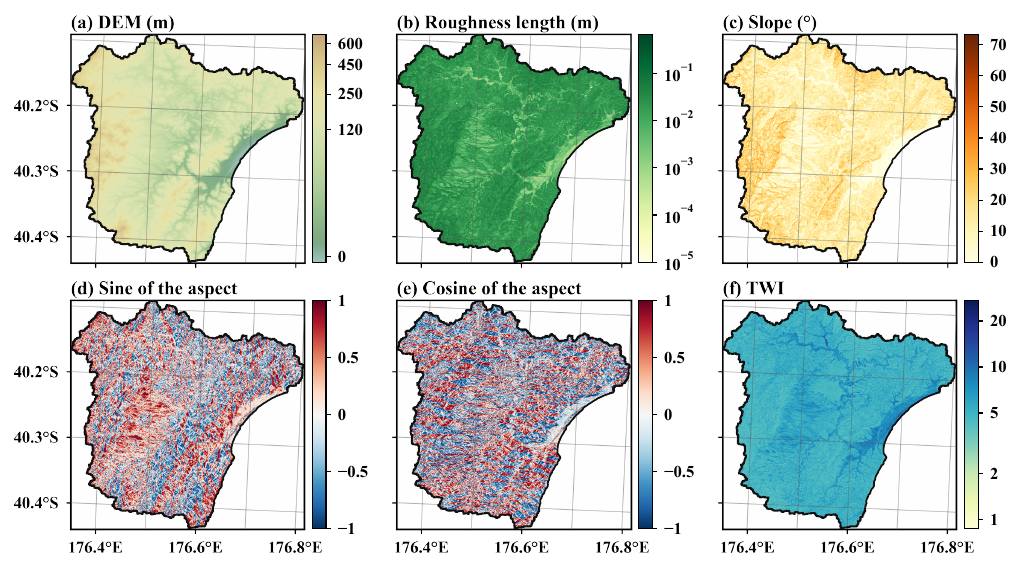}
  \caption{
  Fine-grid topographic features of $\mathbf{X}_\mathrm{f}$ in the P\={o}rangahau catchment: (a) DEM, (b) roughness length, (c) slope, (d) sine and (e) cosine of the aspect, and (f) TWI.
  The seventh channel, the AOI mask, marks the P\={o}rangahau catchment, outlined in black.
  The color bars span the ranges over the 8~m cells inside the P\={o}rangahau catchment: $-2.7$ to 666.5~m for the DEM, $1\times10^{-5}$ to 0.67~m for the roughness length, 0 to 73.3$^{\circ}$ for the slope, $-1$ to 1 for the sine and the cosine of the aspect, and 0.87 to 27.17 for the TWI.
  The color scale of the DEM is piecewise linear, with the same color for the same elevation as in \cref{fig:supp_features}.
  The color scales of the roughness length and the TWI are logarithmic.
  The maps are projected in the New Zealand Transverse Mercator 2000 coordinate system (EPSG:2193), and elevations are referenced to the New Zealand Vertical Datum 2016 (EPSG:7839).
  }
  \label{fig:supp_features_porangahau}
\end{figure*}

\section{Data for Out-of-Distribution and Cross-Catchment Evaluation}
\label{sec:supp_beyond}

\subsection{Rainfall outside the training distribution}
\label{subsec:supp_rainfall}

The rainfall outside the training distribution in \cref{subsec:Q3} is derived from two training and validation scenarios of the benchmark, as shown in \cref{fig:supp_rainfall}.
For the heavier rainfall, the rainfall depth of the 1000-year Return Period, 48-h scenario in every hour and every 1~km cell is multiplied by 1.25, 1.5, 2, or 3.
The spatial and temporal patterns of the rainfall are therefore unchanged, and only its magnitude increases.
For the unseen rainfall patterns, the total rainfall depth of the 100-year Return Period, 48-h scenario in every cell is redistributed between two peaks, one in the first 24~h and one in the last 24~h, in ratios of 1:1 and 2:1.
In each 24-h half, the rainfall follows the asymmetric hyperbolic tangent cumulative hyetograph of HIRDS for a duration of 24~h, with the parameters fitted for New Zealand in Table~11 of \citet{carey2018high}.
The two peaks occur in the hours ending at 14 and 38~h.
In every cell, the largest hourly rainfall depth of the redistributed rainfall is smaller than that of the 1000-year Return Period, 48-h scenario.
The hourly intensity of the unseen rainfall patterns therefore remains within the range of the training scenarios.
These flood scenarios are simulated in the same way as those of the benchmark (\cref{subsec:supp_simulations}).
We conduct the experiments of \cref{subsec:Q3} at $s = 8$, so the coarse-grid simulations are run at a resolution of 64~m.

In \cref{tab:supp_q3_magnitude,tab:supp_q3_magnitude_levels}, the percentage given with each rainfall measures how far the simulated water depth extrapolates beyond the training scenarios.
For every fine-grid cell, the maximum water depth in $\mathbf{Y}$, the simulated fine-grid flood map, is first taken over the 48 output time steps of the 18 training and validation scenarios.
The percentage is the proportion of the flooded cells, counted at each output time step of the evaluated rainfall, at which the water depth in $\mathbf{Y}$ exceeds this maximum by more than 0.1~m.

\subsection{P\={o}rangahau catchment}
\label{subsec:supp_porangahau}

The P\={o}rangahau catchment lies in Hawke's Bay, on the east coast of the North Island of New Zealand, about 225~km south-southwest of the Gisborne catchments (\cref{fig:supp_location}), and was also struck by Cyclone Gabrielle.
We simulate the flood maps with the same configuration and the same sources of data as the benchmark (\cref{subsec:supp_simulations,subsec:supp_features}).
BG-Flood computes the flow within a polygon of 1165.4~km$^{2}$ that contains the whole catchment and extends offshore.
The P\={o}rangahau catchment covers 909.2~km$^{2}$ and serves as the AOI.
The design rainfall and the tide of the flood scenarios in this catchment, as well as the rainfall and the storm tide of Cyclone Gabrielle, are obtained in the same way as in the Gisborne catchments.
As in \cref{subsec:supp_rainfall}, the coarse-grid simulations are run at a resolution of 64~m.

The six fine-grid topographic features of $\mathbf{X}_\mathrm{f}$ in this catchment are derived as in \cref{subsec:supp_features} and mapped in \cref{fig:supp_features_porangahau}.
The dataset of the P\={o}rangahau catchment is built and standardized as in \cref{subsec:supp_datasets} at $s = 8$.
It contains 14,286 training samples and 3,570 validation samples, compared with 121,644 and 30,420 in $\mathcal{D}_8$.

\section{Details of TG-PFT}
\label{sec:supp_tgpft}

\subsection{Architecture}
\label{subsec:supp_architecture}

We use TG-PFT as proposed by \citet{luo2026ptgpft}, with the architecture shown in \cref{fig:teaser}a.
The topography encoder consists of a $3 \times 3$ convolution with a LeakyReLU activation, followed by $n$ blocks.
Each block halves the height and width with $\mathrm{PixelUnshuffle}_2$ and applies a $3 \times 3$ convolution and a LeakyReLU activation.
In the shallow feature extraction module, a $3 \times 3$ convolution maps the three channels of the coarse-grid input, $\mathbf{X}_\mathrm{c}$ and the two coarse-grid auxiliary variables, to 64 channels.
The result and the 64-channel feature map of the topography encoder on the coarse grid are normalized by group normalization with eight groups, concatenated, and fused by a $3 \times 3$ convolution into 96 channels.
The deep feature extraction module then stacks four PFT blocks~\cite{long2025progressive} as in SwinIR~\cite{liang2021swinir}, with a residual connection around each block and around the whole module.
Subsequently, each upsampling block doubles the height and width with a $3 \times 3$ convolution and $\mathrm{PixelShuffle}_2$, followed by a LeakyReLU activation.
The result is concatenated with the feature map of the topography encoder at the same scale and fused by two $3 \times 3$ convolutions with LeakyReLU activations and a residual connection.
The regression head applies a $3 \times 3$ convolution to the output of the last upsampling block and adds the bicubic interpolation of $\mathbf{X}_\mathrm{c}$ through the global residual connection.
The ordinal classification head is a $1 \times 1$ convolution with one output channel for each threshold of \cref{subsec:supp_loss} and is used only during training.

Outside the AOI, the coarse-grid input and $\mathbf{X}_\mathrm{f}$ are filled with zeros, which cannot be distinguished from the zero water depth of dry cells or the zero slope of flat ground inside the AOI.
The AOI mask is therefore given to TG-PFT as the seventh channel of $\mathbf{X}_\mathrm{f}$ to distinguish the cells inside and outside the AOI.
From this mask, averaged onto the coarse grid, an AOI gate scales the features outside the AOI by 0.5 before the deep feature extraction and the upsampling modules.
The hyperparameters of TG-PFT are listed in Table~S3 of \citet{luo2026ptgpft}.

\subsection{Transformation, loss function, and sampling}
\label{subsec:supp_loss}

As in \citet{luo2026ptgpft}, the water depth in $\mathbf{X}_\mathrm{c}$ and $\mathbf{Y}$ is transformed by the inverse hyperbolic sine~\cite{burbidge1988alternative} and standardized by z-scores~\cite{lecun2002efficient,feng2020enhancing}.
The loss function is computed in this transformed space.
Its two terms in \cref{sec:Preliminaries} are defined by \citet{luo2026ptgpft} as
\begin{equation}
\begin{gathered}
    \mathcal{L}_\mathrm{reg} = \frac{\sum_\mathrm{f} \mathbf{M} \odot \left|\hat{\mathbf{Y}} - \mathbf{Y}\right|}{\sum_\mathrm{f} \mathbf{M}}, \\
    \mathcal{L}_\mathrm{ord} = \sum_{r=1}^{K} \frac{\sum_\mathrm{f} \mathbf{M} \odot \mathrm{BCE}\!\left(\hat{\mathbf{L}}^{(r)}, \mathbf{L}^{(r)}\right)}{\sum_\mathrm{f} \mathbf{M}},
\end{gathered}
\label{eq:supp_loss}
\end{equation}
where $\mathbf{M}$ is the AOI mask, $\sum_\mathrm{f}$ runs over all cells of the fine grid, $\hat{\mathbf{L}}^{(r)}$ is channel $r$ of the output of the ordinal classification head, and $\mathrm{BCE}(\cdot,\cdot)$ is the binary cross-entropy at each cell.
The $K = 3$ thresholds are 0.1, 0.5, and 1.0~m, the bounds of the levels of flooding severity in \cref{sec:Preliminaries}, and channel $r$ of the binary target $\mathbf{L}$ is one where the water depth is at least the $r$-th threshold.
The weight $\lambda$ of $\mathcal{L}_\mathrm{ord}$ is 0.2.
In the training split of $\mathcal{D}_8$, 97.0\% of the fine-grid cells inside the AOI are dry~\cite{luo2026ptgpft}.
To address this imbalance between dry and flooded cells, the binary cross-entropy is class-balanced~\cite{xie2015holistically}, and the training samples are drawn by severity-balanced sampling.
This sampling draws a sample more often when more of its cells lie at slight, severe, or extreme flooding.
Both strategies are detailed in Section~3.3 and Text~S2 of \citet{luo2026ptgpft}.

\section{Training and Evaluation}
\label{sec:supp_protocol}

\subsection{Training settings}
\label{subsec:supp_training}

All models in the main paper are trained with the following settings of TG-PFT~\cite{luo2026ptgpft}, except where \cref{sec:supp_models} states otherwise.
All experiments are run with PyTorch 2.5.0 on NVIDIA A100 and H200 GPUs.
The optimizer is AdamW with decay rates of 0.9 and 0.99 for the moment estimates and no weight decay.
The learning rate rises linearly from zero to $5 \times 10^{-4}$ over the first 40,000 of the 1,000,000 iterations and is halved at 150,000, 300,000, 500,000, 700,000, and 900,000 iterations.
Each batch holds 16 training samples drawn by the severity-balanced sampling of \cref{subsec:supp_loss} and is split over four GPUs, four samples on each.
An exponential moving average (EMA) of the parameters with a decay of 0.999 is updated at every iteration, and the EMA parameters at the final iteration are used for evaluation.
The training samples are randomly flipped horizontally and vertically and rotated by 90$^\circ$, each with a probability of 0.5, as in \citet{luo2026ptgpft}.
Each model is trained with a random seed of 61, and TG-PFT is also trained with random seeds of 1202 and 2027 for the mean and the sample standard deviation in \cref{tab:benchmark,tab:supp_benchmark_val}.

\subsection{Fine-tuning and training from scratch}
\label{subsec:supp_finetune}

For the experiments of \cref{subsec:Q3}, TG-PFT and the model without topographic guidance are fine-tuned in the P\={o}rangahau catchment from the EMA parameters obtained by training them in the Gisborne catchments.
The learning rate is $5 \times 10^{-5}$ for the fine-tuning and $5 \times 10^{-4}$ for the training from scratch.
In each setting, both models are trained for 117,454 iterations, which correspond to the same number of epochs as the training of TG-PFT on $\mathcal{D}_8$.
The length of the warmup and the iterations at which the learning rate is halved are scaled from those of \cref{subsec:supp_training} by the ratio of 117,454 to 1,000,000.
All other settings follow \cref{subsec:supp_training}.

\subsection{Evaluation metrics}
\label{subsec:supp_metrics}

Each predicted fine-grid flood map $\hat{\mathbf{Y}}$ is first converted back to meters by inverting the transformation and the standardization of \cref{subsec:supp_loss}.
Negative water depths are then set to zero, in $\hat{\mathbf{Y}}$ as well as in the bicubic interpolation of $\mathbf{X}_\mathrm{c}$ used for comparison.
Except for the SSIM, each metric is computed over the set $\Omega$ of the cells within the AOI of all samples in an evaluation set, as in~\cite{he2023deep,song2025swinflood}.
The RMSE, the NSE, and $\rho$ are
\begin{equation}
\begin{gathered}
    \mathrm{RMSE} = \sqrt{\frac{1}{\left|\Omega\right|}\sum_{\Omega}\left(\hat{y} - y\right)^{2}}, \\
    \mathrm{NSE} = 1 - \frac{\sum_{\Omega}\left(\hat{y} - y\right)^{2}}{\sum_{\Omega}\left(y - \bar{y}\right)^{2}}, \\
    \rho = \frac{\sum_{\Omega}\left(\hat{y} - \bar{\hat{y}}\right)\left(y - \bar{y}\right)}{\sqrt{\sum_{\Omega}\left(\hat{y} - \bar{\hat{y}}\right)^{2}\sum_{\Omega}\left(y - \bar{y}\right)^{2}}},
\end{gathered}
\label{eq:supp_regression}
\end{equation}
where $y$ and $\hat{y}$ are the values of $\mathbf{Y}$ and $\hat{\mathbf{Y}}$ at a cell, each sum runs over the cells in $\Omega$, $\left|\Omega\right|$ is the number of these cells, and the overbar denotes the mean over $\Omega$.

A cell is flooded where the water depth is at least 0.1~m.
The precision, the recall, and the CSI are
\begin{equation}
\begin{gathered}
    \mathrm{Precision} = \frac{\mathrm{TP}}{\mathrm{TP} + \mathrm{FP}}, \qquad \mathrm{Recall} = \frac{\mathrm{TP}}{\mathrm{TP} + \mathrm{FN}}, \\
    \mathrm{CSI} = \frac{\mathrm{TP}}{\mathrm{TP} + \mathrm{FP} + \mathrm{FN}},
\end{gathered}
\label{eq:supp_classification}
\end{equation}
where TP, FP, and FN are the numbers of true positives, false positives, and false negatives, \ie, cells in $\Omega$ that are flooded in both $\mathbf{Y}$ and $\hat{\mathbf{Y}}$, only in $\hat{\mathbf{Y}}$, and only in $\mathbf{Y}$, respectively.
At each level of flooding severity, the precision and the recall of \cref{eq:supp_classification} assess the classification of each cell as in that level or not~\cite{he2023deep,luo2026ptgpft}.
A cell is then a true positive if its water depth lies in that level in both $\mathbf{Y}$ and $\hat{\mathbf{Y}}$, a false positive if only in $\hat{\mathbf{Y}}$, and a false negative if only in $\mathbf{Y}$.
The RMSE at a level is computed over the cells of $\Omega$ that lie in that level in $\mathbf{Y}$.

The PSNR and the SSIM~\cite{wang2004image} are
\begin{equation}
\begin{gathered}
    \mathrm{PSNR} = 10\log_{10}\frac{R^{2}}{\mathrm{RMSE}^{2}}, \\
    \mathrm{SSIM} = \frac{(2\mu_{\hat{y}}\mu_{y} + c_{1})(2\sigma_{\hat{y}y} + c_{2})}{(\mu_{\hat{y}}^{2} + \mu_{y}^{2} + c_{1})(\sigma_{\hat{y}}^{2} + \sigma_{y}^{2} + c_{2})},
\end{gathered}
\label{eq:supp_psnr_ssim}
\end{equation}
where $c_1 = (0.01R)^2$, $c_2 = (0.03R)^2$, and $R$ is the largest water depth in $\mathbf{Y}$ over $\Omega$, the same for all models on an evaluation set.
The local means $\mu_{\hat{y}}$ and $\mu_{y}$, variances $\sigma_{\hat{y}}^{2}$ and $\sigma_{y}^{2}$, and covariance $\sigma_{\hat{y}y}$ of $\hat{y}$ and $y$ are computed in a Gaussian window of $11 \times 11$ cells with a standard deviation of 1.5 cells, after both maps are set to zero outside the AOI.
On the test sets, the SSIM is computed over the cells within the AOI of the whole fine-grid flood map at each output time step and then averaged over these flood maps.
The patches of a validation split do not form whole flood maps, so the local statistics there are computed within each patch, and the SSIM is computed over the cells within the AOI of all patches together, excluding a border of five cells where the window extends beyond the patch.

\section{Implementation of the Compared Models}
\label{sec:supp_models}

\subsection{Existing flood map downscaling models}
\label{subsec:supp_existing}

The seven existing flood map downscaling models of \cref{subsec:Comparisonoffloodmapdownscalingmodels} keep their own architectures and loss functions and are trained with the settings of \cref{subsec:supp_training}, except Flood-LDM.
RSwinUNet is run in its Large variant.
DenseUNet and CBAM-GAN use group normalization in place of batch normalization, as UNet does in \citet{luo2026ptgpft}.
With four samples per GPU, batch statistics are unreliable and are not tracked by the EMA.
\citet{song2026enhancing} and \citet{shen2026attention} stack the coarse-grid flood maps at several output time steps as the input, whereas RSwinUNet and CBAM-GAN here take $\mathbf{X}_\mathrm{c}$ at one output time step.
The discriminator of CBAM-GAN keeps its own Adam optimizer, with decay rates of 0.5 and 0.999 for the moment estimates.

Flood-LDM keeps the loss function, optimizer, noise schedule, and sampler of its pixel-space variant and is trained for 400,000 iterations, as in \citet{neo2026flood}.
Its diffusion variable is the water depth transformed by the inverse hyperbolic sine and mapped linearly to $[-1, 1]$, with dry cells at $-1$.
As in \citet{neo2026flood}, the reverse diffusion starts from the coarse-grid flood map noised to an intermediate step.
This starting step is chosen from 50, 150, 500, and 1000 on 256 patches of the validation split.
It is set to 50, as the mean squared error at 50 is within 1\% of that at 150, the lowest of the four.
One sample is drawn for each patch, with a random seed derived from that of \cref{subsec:supp_training}.

\subsection{TG-SAT, PFT, and SAT}
\label{subsec:supp_sat}

PFT is implemented as in Text~S10 of \citet{luo2026ptgpft}, and each of its upsampling blocks omits the concatenation and the two convolutions that fuse the feature map of the topography encoder.
TG-SAT and SAT take the blocks of their deep feature extraction modules from the released code of SAT~\cite{tran2026sat}, and their other parts are those of TG-PFT and PFT, respectively.

\begin{table*}[t]
  \centering
  \small
  \setlength{\tabcolsep}{3pt}
  \caption{
  As \cref{tab:benchmark}, but on the validation split.
  }
  \label{tab:supp_benchmark_val}
  \begin{tabular*}{\textwidth}{@{\extracolsep{\fill}}lcccccccc@{}}
    \toprule
    Model & RMSE~$\downarrow$ & NSE~$\uparrow$ & Correlation $\rho$~$\uparrow$ & Precision~$\uparrow$ & Recall~$\uparrow$ & CSI~$\uparrow$ & PSNR~$\uparrow$ & SSIM~$\uparrow$ \\
    \midrule
    Bicubic interpolation & 0.411 & $-$0.344 & 0.348 & 0.396 & 0.555 & 0.301 & 34.45 & 0.958 \\
    UNet~\cite{he2023deep} & 0.080 & 0.950 & 0.975 & 0.859 & \underline{0.911} & 0.793 & 48.72 & 0.994 \\
    DenseUNet~\cite{song2025rapid} & \underline{0.078} & \underline{0.952} & \underline{0.976} & \underline{0.952} & 0.882 & \underline{0.844} & \underline{48.94} & \underline{0.995} \\
    CBAM-GAN~\cite{shen2026attention} & 0.161 & 0.793 & 0.891 & 0.907 & 0.646 & 0.606 & 42.58 & 0.982 \\
    FLO-SR~\cite{choi2025flo} & 0.210 & 0.648 & 0.806 & 0.853 & 0.578 & 0.525 & 40.27 & 0.978 \\
    SwinFlood~\cite{song2025swinflood} & 0.088 & 0.939 & 0.969 & 0.829 & 0.910 & 0.766 & 47.87 & 0.994 \\
    RSwinUNet~\cite{song2026enhancing} & 0.135 & 0.854 & 0.925 & 0.909 & 0.794 & 0.736 & 44.11 & 0.989 \\
    Flood-LDM~\cite{neo2026flood} & 0.333 & 0.119 & 0.441 & 0.377 & 0.576 & 0.295 & 36.29 & 0.956 \\
    \midrule
    TG-PFT~\cite{luo2026ptgpft} & \textbf{0.055}\textsubscript{$\pm$0.001} & \textbf{0.976}\textsubscript{$\pm$0.001} & \textbf{0.988}\textsubscript{$\pm$0.000} & \textbf{0.969}\textsubscript{$\pm$0.001} & \textbf{0.931}\textsubscript{$\pm$0.002} & \textbf{0.904}\textsubscript{$\pm$0.003} & \textbf{51.88}\textsubscript{$\pm$0.10} & \textbf{0.997}\textsubscript{$\pm$0.000} \\
    \bottomrule
  \end{tabular*}
  \par\medskip
  \begin{tabular*}{\textwidth}{@{\extracolsep{\fill}}lccccccccc@{}}
    \toprule
    \multirow{2}{*}{Model} & \multicolumn{3}{c}{Slight flooding} & \multicolumn{3}{c}{Severe flooding} & \multicolumn{3}{c}{Extreme flooding} \\
    \cmidrule(lr){2-4} \cmidrule(lr){5-7} \cmidrule(lr){8-10}
     & Precision~$\uparrow$ & Recall~$\uparrow$ & RMSE~$\downarrow$ & Precision~$\uparrow$ & Recall~$\uparrow$ & RMSE~$\downarrow$ & Precision~$\uparrow$ & Recall~$\uparrow$ & RMSE~$\downarrow$ \\
    \midrule
    Bicubic interpolation & 0.149 & 0.275 & 0.803 & 0.123 & 0.177 & 1.021 & 0.354 & 0.346 & 2.480 \\
    UNet~\cite{he2023deep} & 0.580 & \underline{0.692} & \underline{0.176} & 0.644 & 0.674 & 0.270 & 0.928 & 0.877 & 0.632 \\
    DenseUNet~\cite{song2025rapid} & \underline{0.780} & 0.676 & 0.189 & \underline{0.714} & \underline{0.700} & 0.295 & 0.932 & \underline{0.889} & \underline{0.615} \\
    CBAM-GAN~\cite{shen2026attention} & 0.638 & 0.410 & 0.261 & 0.636 & 0.474 & 0.485 & 0.910 & 0.690 & 1.356 \\
    FLO-SR~\cite{choi2025flo} & 0.476 & 0.315 & 0.304 & 0.485 & 0.348 & 0.559 & 0.863 & 0.580 & 1.794 \\
    SwinFlood~\cite{song2025swinflood} & 0.543 & 0.681 & 0.187 & 0.588 & \underline{0.700} & \underline{0.260} & \underline{0.938} & 0.850 & 0.703 \\
    RSwinUNet~\cite{song2026enhancing} & 0.654 & 0.542 & 0.268 & 0.587 & 0.541 & 0.443 & 0.883 & 0.784 & 1.108 \\
    Flood-LDM~\cite{neo2026flood} & 0.109 & 0.288 & 0.568 & 0.151 & 0.179 & 0.811 & 0.472 & 0.317 & 2.464 \\
    \midrule
    TG-PFT~\cite{luo2026ptgpft} & \textbf{0.861}\textsubscript{$\pm$0.008} & \textbf{0.786}\textsubscript{$\pm$0.008} & \textbf{0.141}\textsubscript{$\pm$0.005} & \textbf{0.804}\textsubscript{$\pm$0.010} & \textbf{0.805}\textsubscript{$\pm$0.012} & \textbf{0.213}\textsubscript{$\pm$0.008} & \textbf{0.953}\textsubscript{$\pm$0.003} & \textbf{0.937}\textsubscript{$\pm$0.004} & \textbf{0.424}\textsubscript{$\pm$0.008} \\
    \bottomrule
  \end{tabular*}
\end{table*}

\begin{figure*}[t]
  \centering
  \includegraphics[width=\textwidth]{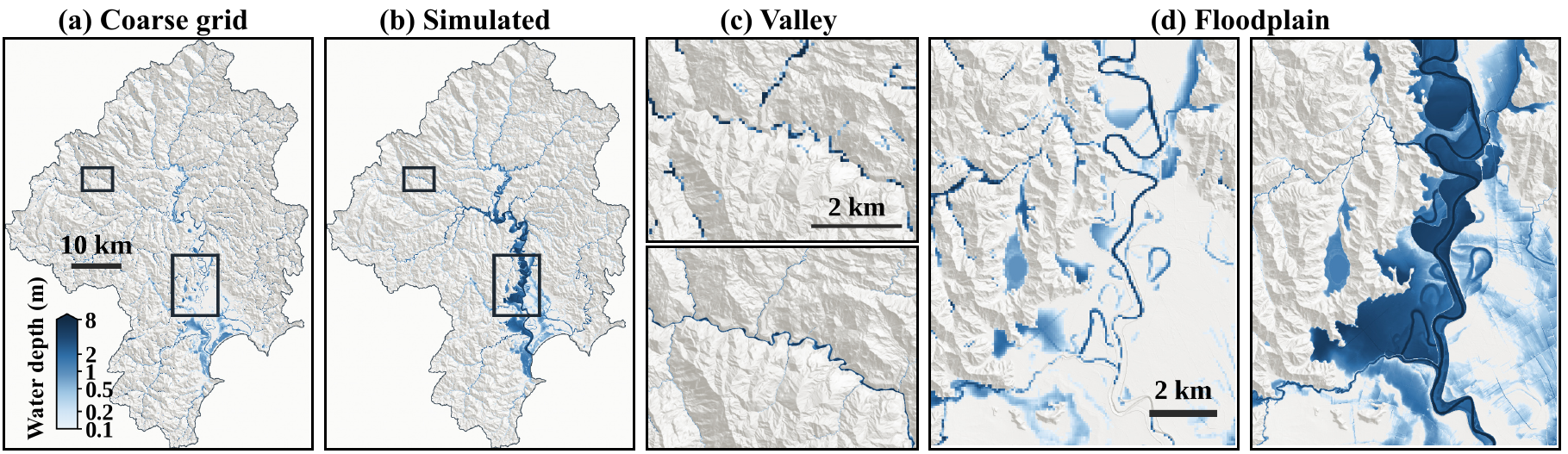}
  \caption{
  Flood maps of the water depth on the 100-year Return Period test set at 28~h, as in \cref{fig:benchmark_maps}.
  (a) Coarse-grid flood map $\mathbf{X}_\mathrm{c}$ at 64~m and (b) simulated fine-grid flood map $\mathbf{Y}$ at 8~m over the Gisborne catchments, with the valley and the floodplain windows marked by the black boxes.
  (c) Valley window, with $\mathbf{X}_\mathrm{c}$ at the top and $\mathbf{Y}$ at the bottom.
  (d) Floodplain window, with $\mathbf{X}_\mathrm{c}$ on the left and $\mathbf{Y}$ on the right.
  }
  \label{fig:supp_benchmark_maps}
\end{figure*}

\begin{figure*}[t]
  \centering
  \includegraphics[width=0.96\textwidth]{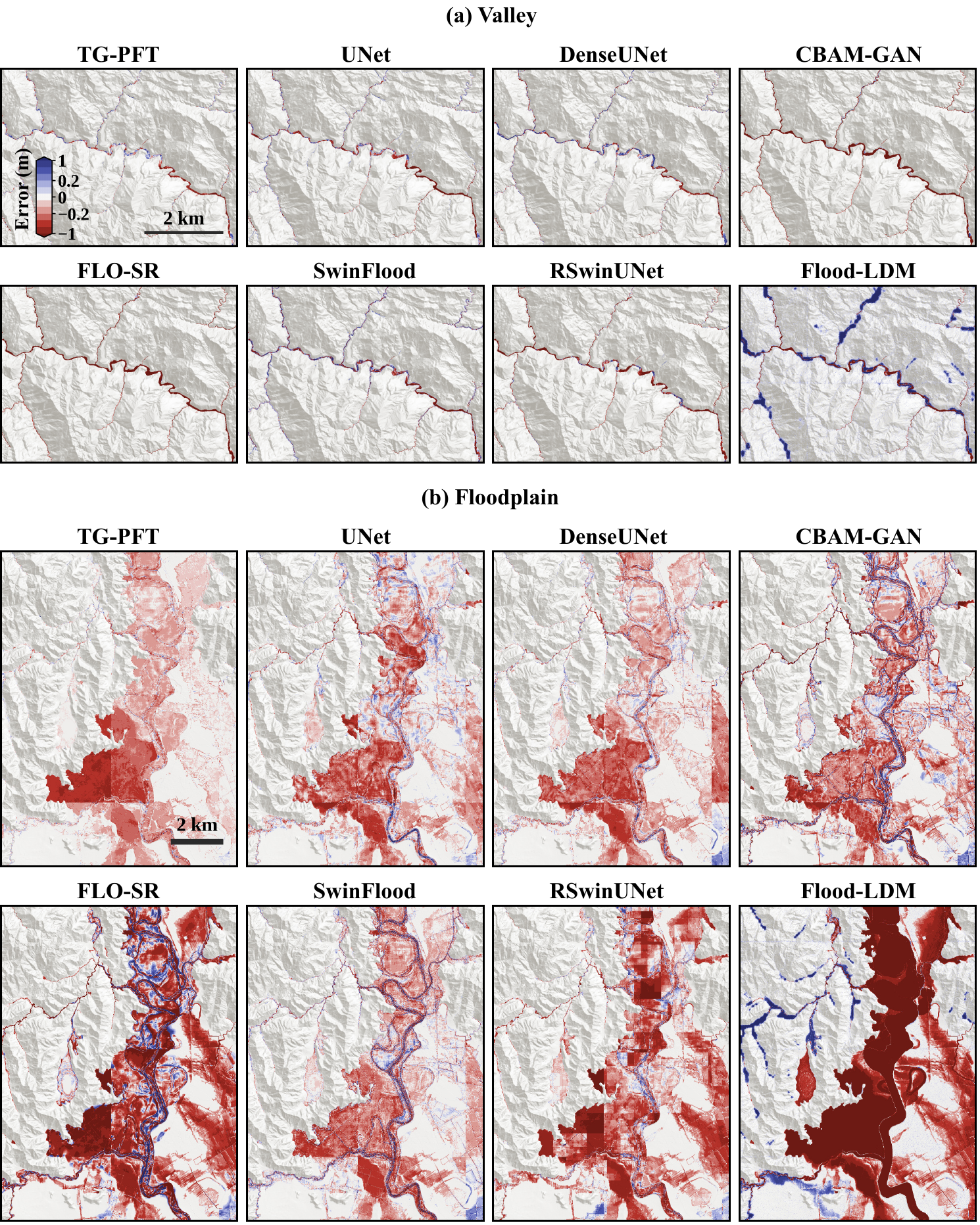}
  \caption{
  Error maps $\hat{\mathbf{Y}} - \mathbf{Y}$ of TG-PFT and the seven existing flood map downscaling models in (a) the valley window and (b) the floodplain window of \cref{fig:supp_benchmark_maps}, drawn as in \cref{fig:benchmark_maps}.
  }
  \label{fig:supp_benchmark_errors}
\end{figure*}

\begin{table}[t]
  \centering
  \small
  \setlength{\tabcolsep}{4pt}
  \caption{
  Performance of TG-PFT, the seven existing flood map downscaling models, and the bicubic interpolation in the urban window of \cref{fig:benchmark_maps} and the valley and floodplain windows of \cref{fig:supp_benchmark_maps}, on the 100-year Return Period test set at 28~h.
  Results are computed over the cells within the AOI in each window, and the RMSE$^{*}$ only over the cells that are flooded in $\mathbf{Y}$ or $\hat{\mathbf{Y}}$.
  Flooded is the percentage of the window flooded in $\hat{\mathbf{Y}}$, and the percentage flooded in $\mathbf{Y}$ is given in brackets after the name of each window.
  Results style: \textbf{best}, \underline{second best}.
  }
  \label{tab:supp_benchmark_windows}
  \begin{tabular*}{\columnwidth}{@{\extracolsep{\fill}}lcccc@{}}
    \toprule
    Model & Flooded & RMSE & RMSE$^{*}$ & CSI \\
    \midrule
    \multicolumn{5}{@{}l}{\textbf{Urban} (39.0\% flooded)} \\
    \quad Bicubic interpolation & 34.7 & 1.005 & 1.517 & 0.679 \\
    \quad UNet~\cite{he2023deep} & 38.0 & 0.111 & 0.175 & 0.930 \\
    \quad DenseUNet~\cite{song2025rapid} & 37.9 & \underline{0.109} & \underline{0.173} & \underline{0.935} \\
    \quad CBAM-GAN~\cite{shen2026attention} & 36.8 & 0.247 & 0.389 & 0.870 \\
    \quad FLO-SR~\cite{choi2025flo} & 36.3 & 0.414 & 0.647 & 0.837 \\
    \quad SwinFlood~\cite{song2025swinflood} & 39.0 & 0.168 & 0.264 & 0.920 \\
    \quad RSwinUNet~\cite{song2026enhancing} & 37.2 & 0.187 & 0.296 & 0.912 \\
    \quad Flood-LDM~\cite{neo2026flood} & 33.3 & 1.031 & 1.571 & 0.679 \\
    \cmidrule(l{1em}){1-5}
    \quad TG-PFT~\cite{luo2026ptgpft} & 37.8 & \textbf{0.069} & \textbf{0.111} & \textbf{0.961} \\
    \midrule
    \multicolumn{5}{@{}l}{\textbf{Valley} (2.3\% flooded)} \\
    \quad Bicubic interpolation & 6.8 & 0.883 & 3.180 & 0.178 \\
    \quad UNet~\cite{he2023deep} & 2.5 & 0.172 & 1.048 & 0.792 \\
    \quad DenseUNet~\cite{song2025rapid} & 2.3 & \underline{0.123} & \underline{0.776} & \underline{0.830} \\
    \quad CBAM-GAN~\cite{shen2026attention} & 0.3 & 0.474 & 3.038 & 0.087 \\
    \quad FLO-SR~\cite{choi2025flo} & 0.1 & 0.478 & 3.131 & 0.018 \\
    \quad SwinFlood~\cite{song2025swinflood} & 3.0 & 0.187 & 1.047 & 0.672 \\
    \quad RSwinUNet~\cite{song2026enhancing} & 1.7 & 0.212 & 1.371 & 0.690 \\
    \quad Flood-LDM~\cite{neo2026flood} & 6.8 & 0.580 & 2.126 & 0.231 \\
    \cmidrule(l{1em}){1-5}
    \quad TG-PFT~\cite{luo2026ptgpft} & 2.2 & \textbf{0.092} & \textbf{0.592} & \textbf{0.875} \\
    \midrule
    \multicolumn{5}{@{}l}{\textbf{Floodplain} (41.2\% flooded)} \\
    \quad Bicubic interpolation & 18.9 & 1.571 & 2.348 & 0.341 \\
    \quad UNet~\cite{he2023deep} & 38.9 & 0.152 & 0.235 & 0.910 \\
    \quad DenseUNet~\cite{song2025rapid} & 38.3 & \underline{0.138} & \underline{0.214} & \underline{0.913} \\
    \quad CBAM-GAN~\cite{shen2026attention} & 37.9 & 0.265 & 0.407 & 0.867 \\
    \quad FLO-SR~\cite{choi2025flo} & 31.2 & 0.640 & 0.980 & 0.696 \\
    \quad SwinFlood~\cite{song2025swinflood} & 39.0 & 0.211 & 0.324 & 0.902 \\
    \quad RSwinUNet~\cite{song2026enhancing} & 33.4 & 0.285 & 0.443 & 0.797 \\
    \quad Flood-LDM~\cite{neo2026flood} & 17.5 & 1.596 & 2.401 & 0.330 \\
    \cmidrule(l{1em}){1-5}
    \quad TG-PFT~\cite{luo2026ptgpft} & 38.9 & \textbf{0.128} & \textbf{0.199} & \textbf{0.939} \\
    \bottomrule
  \end{tabular*}
\end{table}

\section{Additional Results}
\label{sec:supp_results}

This section gives additional results of the experiments in \crefrange{subsec:Comparisonoffloodmapdownscalingmodels}{subsec:Q3}.

\subsection{Comparison of flood map downscaling models}
\label{subsec:supp_results_benchmark}

\Cref{tab:supp_benchmark_val} gives the results of \cref{tab:benchmark} on the validation split.
\Cref{fig:supp_benchmark_maps,fig:supp_benchmark_errors} extend \cref{fig:benchmark_maps} to a valley window and a floodplain window.
\Cref{tab:supp_benchmark_windows} gives the performance of the eight models in these two windows and in the urban window of \cref{fig:benchmark_maps}.

\subsection{What does topographic guidance contribute to flood map downscaling, and how?}
\label{subsec:supp_results_q1}

\Cref{tab:supp_q1_retrained_test,tab:supp_q1_retrained_val} give all eight metrics and the results at each level of flooding severity of the models in \cref{tab:q1_retrained}, on the 100-year Return Period test set and the validation split, respectively.
They also include the two models retrained without either coarse-grid auxiliary variable.
\Cref{tab:supp_q1_inference_test,tab:supp_q1_inference_val} give the same for \cref{tab:q1_inference}, together with the noise of 0.25~m and the shifts to the east.

\begin{table*}[t]
  \centering
  \small
  \caption{
  As \cref{tab:q1_retrained}, but with all eight metrics and the results at each level of flooding severity.
  TG-PFT is also retrained without the water surface elevation or the DEM in the coarse-grid input.
  }
  \label{tab:supp_q1_retrained_test}
  \begin{tabular*}{\textwidth}{@{\extracolsep{\fill}}lcccccccc@{}}
    \toprule
    Model & RMSE & NSE & Correlation $\rho$ & Precision & Recall & CSI & PSNR & SSIM \\
    \midrule
    TG-PFT & \textbf{0.062} & \textbf{0.982} & \textbf{0.991} & \textbf{0.970} & \textbf{0.929} & \textbf{0.903} & \textbf{50.82} & \textbf{0.996} \\
    w/o DEM & 0.070 & 0.977 & \underline{0.989} & 0.963 & 0.920 & 0.889 & 49.76 & \underline{0.995} \\
    w/o roughness length & 0.070 & \underline{0.978} & \underline{0.989} & 0.963 & 0.919 & 0.888 & 49.86 & \underline{0.995} \\
    w/o slope & 0.075 & 0.974 & 0.987 & 0.960 & 0.914 & 0.881 & 49.15 & 0.994 \\
    w/o aspect & 0.080 & 0.971 & 0.985 & 0.957 & 0.910 & 0.875 & 48.68 & 0.994 \\
    w/o TWI & 0.071 & 0.977 & 0.988 & 0.961 & 0.918 & 0.885 & 49.63 & \underline{0.995} \\
    \midrule
    DEM only & \underline{0.069} & \underline{0.978} & \underline{0.989} & \underline{0.965} & \underline{0.922} & \underline{0.893} & \underline{49.95} & \textbf{0.996} \\
    w/o topographic guidance & 0.115 & 0.939 & 0.969 & 0.932 & 0.857 & 0.807 & 45.47 & 0.988 \\
    \midrule
    w/o water surface elevation & 0.071 & 0.977 & \underline{0.989} & 0.964 & 0.919 & 0.888 & 49.72 & \underline{0.995} \\
    w/o coarse-grid DEM & 0.071 & 0.977 & \underline{0.989} & 0.963 & 0.918 & 0.887 & 49.73 & \underline{0.995} \\
    \bottomrule
  \end{tabular*}
  \par\medskip
  \begin{tabular*}{\textwidth}{@{\extracolsep{\fill}}lccccccccc@{}}
    \toprule
    \multirow{2}{*}{Model} & \multicolumn{3}{c}{Slight flooding} & \multicolumn{3}{c}{Severe flooding} & \multicolumn{3}{c}{Extreme flooding} \\
    \cmidrule(lr){2-4} \cmidrule(lr){5-7} \cmidrule(lr){8-10}
     & Precision & Recall & RMSE & Precision & Recall & RMSE & Precision & Recall & RMSE \\
    \midrule
    TG-PFT & \textbf{0.808} & \textbf{0.738} & \textbf{0.151} & \textbf{0.751} & \textbf{0.759} & \textbf{0.217} & \textbf{0.963} & \textbf{0.929} & \textbf{0.362} \\
    w/o DEM & 0.784 & 0.711 & 0.163 & 0.727 & 0.736 & 0.238 & 0.956 & 0.921 & 0.418 \\
    w/o roughness length & 0.784 & 0.710 & 0.163 & 0.728 & 0.736 & 0.239 & 0.957 & 0.921 & 0.411 \\
    w/o slope & 0.767 & 0.694 & 0.172 & 0.710 & 0.718 & 0.253 & 0.954 & 0.913 & 0.453 \\
    w/o aspect & 0.743 & 0.675 & 0.187 & 0.686 & 0.699 & 0.269 & 0.949 & 0.904 & 0.480 \\
    w/o TWI & 0.779 & 0.702 & 0.171 & 0.721 & 0.735 & 0.245 & 0.955 & 0.920 & 0.420 \\
    \midrule
    DEM only & \underline{0.800} & \underline{0.727} & \underline{0.158} & \textbf{0.751} & \underline{0.758} & \underline{0.230} & \underline{0.961} & \underline{0.928} & \underline{0.399} \\
    w/o topographic guidance & 0.660 & 0.595 & 0.230 & 0.630 & 0.609 & 0.360 & 0.937 & 0.855 & 0.707 \\
    \midrule
    w/o water surface elevation & 0.783 & 0.711 & 0.162 & \underline{0.729} & 0.735 & 0.239 & 0.958 & 0.919 & 0.421 \\
    w/o coarse-grid DEM & 0.782 & 0.708 & 0.162 & 0.724 & 0.732 & 0.239 & 0.957 & 0.918 & 0.420 \\
    \bottomrule
  \end{tabular*}
\end{table*}

\begin{table*}[t]
  \centering
  \small
  \caption{
  As \cref{tab:supp_q1_retrained_test}, but on the validation split.
  }
  \label{tab:supp_q1_retrained_val}
  \begin{tabular*}{\textwidth}{@{\extracolsep{\fill}}lcccccccc@{}}
    \toprule
    Model & RMSE & NSE & Correlation $\rho$ & Precision & Recall & CSI & PSNR & SSIM \\
    \midrule
    TG-PFT & \textbf{0.054} & \textbf{0.977} & \textbf{0.988} & \textbf{0.970} & \textbf{0.933} & \textbf{0.907} & \textbf{51.88} & \textbf{0.997} \\
    w/o DEM & 0.064 & 0.967 & 0.983 & 0.961 & 0.918 & 0.885 & 50.57 & \underline{0.996} \\
    w/o roughness length & 0.065 & 0.967 & 0.983 & 0.961 & 0.916 & 0.883 & 50.54 & \underline{0.996} \\
    w/o slope & 0.069 & 0.963 & 0.981 & 0.957 & 0.911 & 0.876 & 50.01 & \underline{0.996} \\
    w/o aspect & 0.071 & 0.960 & 0.980 & 0.954 & 0.908 & 0.869 & 49.74 & \underline{0.996} \\
    w/o TWI & 0.066 & 0.966 & 0.983 & 0.960 & 0.914 & 0.880 & 50.38 & \underline{0.996} \\
    \midrule
    DEM only & \underline{0.062} & \underline{0.970} & \underline{0.985} & \underline{0.964} & \underline{0.921} & \underline{0.891} & \underline{50.94} & \textbf{0.997} \\
    w/o topographic guidance & 0.096 & 0.927 & 0.963 & 0.927 & 0.854 & 0.800 & 47.11 & 0.992 \\
    \midrule
    w/o water surface elevation & 0.066 & 0.965 & 0.982 & 0.960 & 0.916 & 0.882 & 50.28 & \underline{0.996} \\
    w/o coarse-grid DEM & 0.066 & 0.965 & 0.983 & 0.961 & 0.915 & 0.882 & 50.34 & \underline{0.996} \\
    \bottomrule
  \end{tabular*}
  \par\medskip
  \begin{tabular*}{\textwidth}{@{\extracolsep{\fill}}lccccccccc@{}}
    \toprule
    \multirow{2}{*}{Model} & \multicolumn{3}{c}{Slight flooding} & \multicolumn{3}{c}{Severe flooding} & \multicolumn{3}{c}{Extreme flooding} \\
    \cmidrule(lr){2-4} \cmidrule(lr){5-7} \cmidrule(lr){8-10}
     & Precision & Recall & RMSE & Precision & Recall & RMSE & Precision & Recall & RMSE \\
    \midrule
    TG-PFT & \textbf{0.870} & \textbf{0.795} & \textbf{0.135} & \textbf{0.815} & \textbf{0.819} & \textbf{0.205} & \textbf{0.957} & \textbf{0.940} & \textbf{0.417} \\
    w/o DEM & 0.828 & 0.753 & 0.161 & 0.765 & 0.765 & 0.249 & 0.943 & 0.919 & 0.502 \\
    w/o roughness length & 0.829 & 0.751 & 0.161 & 0.765 & 0.764 & 0.251 & 0.943 & 0.918 & 0.504 \\
    w/o slope & 0.812 & 0.737 & 0.168 & 0.746 & 0.746 & 0.261 & 0.939 & 0.909 & 0.540 \\
    w/o aspect & 0.792 & 0.721 & 0.177 & 0.727 & 0.728 & 0.273 & 0.935 & 0.901 & 0.558 \\
    w/o TWI & 0.822 & 0.744 & 0.164 & 0.759 & 0.758 & 0.252 & 0.942 & 0.915 & 0.514 \\
    \midrule
    DEM only & \underline{0.847} & \underline{0.770} & \underline{0.152} & \underline{0.789} & \underline{0.787} & \underline{0.235} & \underline{0.949} & \underline{0.927} & \underline{0.478} \\
    w/o topographic guidance & 0.706 & 0.643 & 0.212 & 0.659 & 0.630 & 0.349 & 0.920 & 0.840 & 0.771 \\
    \midrule
    w/o water surface elevation & 0.826 & 0.751 & 0.165 & 0.763 & 0.760 & 0.255 & 0.941 & 0.916 & 0.519 \\
    w/o coarse-grid DEM & 0.826 & 0.752 & 0.160 & 0.764 & 0.762 & 0.251 & 0.944 & 0.915 & 0.519 \\
    \bottomrule
  \end{tabular*}
\end{table*}

\begin{table*}[t]
  \centering
  \small
  \renewcommand{\arraystretch}{0.95}
  \caption{
  As \cref{tab:q1_inference}, but with all eight metrics and the results at each level of flooding severity.
  The noise with a standard deviation of 0.25~m and the shifts to the east are also included.
  }
  \label{tab:supp_q1_inference_test}
  \begin{tabular*}{\textwidth}{@{\extracolsep{\fill}}lcccccccc@{}}
    \toprule
    Input & RMSE & NSE & Correlation $\rho$ & Precision & Recall & CSI & PSNR & SSIM \\
    \midrule
    TG-PFT & 0.062 & 0.982 & 0.991 & 0.970 & 0.929 & 0.903 & 50.82 & 0.996 \\
    \multicolumn{9}{@{}l}{Replaced by the mean} \\
    \quad DEM & 0.089 & 0.963 & 0.984 & 0.958 & 0.908 & 0.873 & 47.69 & 0.994 \\
    \quad Roughness length & 0.112 & 0.942 & 0.973 & 0.903 & 0.876 & 0.801 & 45.69 & 0.990 \\
    \quad Slope & 0.408 & 0.238 & 0.593 & 0.892 & 0.296 & 0.286 & 34.50 & 0.962 \\
    \quad Aspect & 0.313 & 0.551 & 0.795 & 0.810 & 0.694 & 0.597 & 36.79 & 0.967 \\
    \quad TWI & 0.331 & 0.498 & 0.726 & 0.897 & 0.524 & 0.495 & 36.31 & 0.968 \\
    \multicolumn{9}{@{}l}{Noisy DEM, standard deviation (m)} \\
    \quad 0.1 & 0.076 & 0.974 & 0.987 & 0.955 & 0.891 & 0.855 & 49.09 & 0.994 \\
    \quad 0.25 & 0.116 & 0.939 & 0.970 & 0.937 & 0.821 & 0.778 & 45.45 & 0.990 \\
    \quad 0.5 & 0.171 & 0.866 & 0.932 & 0.900 & 0.729 & 0.675 & 42.04 & 0.982 \\
    \quad 1 & 0.248 & 0.718 & 0.849 & 0.859 & 0.572 & 0.523 & 38.81 & 0.970 \\
    \quad 0.5, not recomputed & 0.062 & 0.982 & 0.991 & 0.970 & 0.929 & 0.903 & 50.82 & 0.996 \\
    \multicolumn{9}{@{}l}{Shifted to the north (m)} \\
    \quad 8 & 0.156 & 0.889 & 0.943 & 0.895 & 0.856 & 0.778 & 42.86 & 0.985 \\
    \quad 16 & 0.225 & 0.769 & 0.881 & 0.830 & 0.792 & 0.682 & 39.68 & 0.975 \\
    \quad 32 & 0.308 & 0.565 & 0.774 & 0.758 & 0.718 & 0.585 & 36.94 & 0.964 \\
    \multicolumn{9}{@{}l}{Shifted to the east (m)} \\
    \quad 8 & 0.157 & 0.887 & 0.942 & 0.892 & 0.853 & 0.773 & 42.79 & 0.984 \\
    \quad 16 & 0.227 & 0.763 & 0.879 & 0.825 & 0.788 & 0.675 & 39.57 & 0.974 \\
    \quad 32 & 0.316 & 0.543 & 0.763 & 0.750 & 0.713 & 0.576 & 36.72 & 0.963 \\
    \multicolumn{9}{@{}l}{Lower resolution, block size (m)} \\
    \quad 16 & 0.115 & 0.939 & 0.970 & 0.908 & 0.881 & 0.809 & 45.47 & 0.989 \\
    \quad 32 & 0.197 & 0.823 & 0.909 & 0.811 & 0.812 & 0.683 & 40.83 & 0.977 \\
    \quad 64 & 0.307 & 0.567 & 0.753 & 0.691 & 0.733 & 0.552 & 36.95 & 0.963 \\
    \bottomrule
  \end{tabular*}
  \par\medskip
  \begin{tabular*}{\textwidth}{@{\extracolsep{\fill}}lccccccccc@{}}
    \toprule
    \multirow{2}{*}{Input} & \multicolumn{3}{c}{Slight flooding} & \multicolumn{3}{c}{Severe flooding} & \multicolumn{3}{c}{Extreme flooding} \\
    \cmidrule(lr){2-4} \cmidrule(lr){5-7} \cmidrule(lr){8-10}
     & Precision & Recall & RMSE & Precision & Recall & RMSE & Precision & Recall & RMSE \\
    \midrule
    TG-PFT & 0.808 & 0.738 & 0.151 & 0.751 & 0.759 & 0.217 & 0.963 & 0.929 & 0.362 \\
    \multicolumn{10}{@{}l}{Replaced by the mean} \\
    \quad DEM & 0.742 & 0.681 & 0.171 & 0.682 & 0.689 & 0.262 & 0.955 & 0.900 & 0.555 \\
    \quad Roughness length & 0.554 & 0.545 & 0.225 & 0.524 & 0.559 & 0.337 & 0.927 & 0.854 & 0.698 \\
    \quad Slope & 0.293 & 0.070 & 0.723 & 0.215 & 0.056 & 1.222 & 0.758 & 0.321 & 2.595 \\
    \quad Aspect & 0.327 & 0.371 & 0.286 & 0.296 & 0.307 & 0.505 & 0.893 & 0.535 & 2.104 \\
    \quad TWI & 0.276 & 0.162 & 0.418 & 0.255 & 0.195 & 0.679 & 0.833 & 0.423 & 2.171 \\
    \multicolumn{10}{@{}l}{Noisy DEM, standard deviation (m)} \\
    \quad 0.1 & 0.694 & 0.601 & 0.189 & 0.638 & 0.641 & 0.271 & 0.949 & 0.898 & 0.445 \\
    \quad 0.25 & 0.527 & 0.404 & 0.253 & 0.468 & 0.469 & 0.386 & 0.921 & 0.826 & 0.708 \\
    \quad 0.5 & 0.375 & 0.238 & 0.362 & 0.313 & 0.302 & 0.551 & 0.843 & 0.727 & 1.055 \\
    \quad 1 & 0.267 & 0.130 & 0.477 & 0.217 & 0.162 & 0.724 & 0.752 & 0.564 & 1.557 \\
    \quad 0.5, not recomputed & 0.808 & 0.738 & 0.151 & 0.751 & 0.759 & 0.217 & 0.963 & 0.929 & 0.362 \\
    \multicolumn{10}{@{}l}{Shifted to the north (m)} \\
    \quad 8 & 0.655 & 0.597 & 0.350 & 0.587 & 0.592 & 0.454 & 0.871 & 0.839 & 0.877 \\
    \quad 16 & 0.580 & 0.528 & 0.418 & 0.515 & 0.519 & 0.571 & 0.807 & 0.774 & 1.260 \\
    \quad 32 & 0.488 & 0.445 & 0.522 & 0.431 & 0.434 & 0.714 & 0.734 & 0.694 & 1.712 \\
    \multicolumn{10}{@{}l}{Shifted to the east (m)} \\
    \quad 8 & 0.644 & 0.588 & 0.355 & 0.576 & 0.583 & 0.459 & 0.868 & 0.837 & 0.884 \\
    \quad 16 & 0.564 & 0.514 & 0.428 & 0.500 & 0.504 & 0.584 & 0.803 & 0.771 & 1.277 \\
    \quad 32 & 0.467 & 0.427 & 0.546 & 0.412 & 0.416 & 0.746 & 0.726 & 0.689 & 1.754 \\
    \multicolumn{10}{@{}l}{Lower resolution, block size (m)} \\
    \quad 16 & 0.590 & 0.597 & 0.254 & 0.543 & 0.565 & 0.369 & 0.920 & 0.842 & 0.695 \\
    \quad 32 & 0.425 & 0.470 & 0.402 & 0.382 & 0.418 & 0.548 & 0.828 & 0.740 & 1.145 \\
    \quad 64 & 0.300 & 0.362 & 0.551 & 0.257 & 0.311 & 0.697 & 0.680 & 0.615 & 1.734 \\
    \bottomrule
  \end{tabular*}
\end{table*}

\begin{table*}[t]
  \centering
  \small
  \caption{
  As \cref{tab:supp_q1_inference_test}, but on the validation split.
  }
  \label{tab:supp_q1_inference_val}
  \begin{tabular*}{\textwidth}{@{\extracolsep{\fill}}lcccccccc@{}}
    \toprule
    Input & RMSE & NSE & Correlation $\rho$ & Precision & Recall & CSI & PSNR & SSIM \\
    \midrule
    TG-PFT & 0.054 & 0.977 & 0.988 & 0.970 & 0.933 & 0.907 & 51.88 & 0.997 \\
    \multicolumn{9}{@{}l}{Replaced by the mean} \\
    \quad DEM & 0.076 & 0.954 & 0.978 & 0.948 & 0.905 & 0.862 & 49.07 & 0.996 \\
    \quad Roughness length & 0.102 & 0.917 & 0.960 & 0.889 & 0.850 & 0.769 & 46.56 & 0.992 \\
    \quad Slope & 0.329 & 0.137 & 0.563 & 0.823 & 0.296 & 0.278 & 36.38 & 0.971 \\
    \quad Aspect & 0.251 & 0.497 & 0.757 & 0.816 & 0.609 & 0.536 & 38.73 & 0.976 \\
    \quad TWI & 0.268 & 0.430 & 0.665 & 0.852 & 0.449 & 0.417 & 38.18 & 0.975 \\
    \multicolumn{9}{@{}l}{Noisy DEM, standard deviation (m)} \\
    \quad 0.1 & 0.068 & 0.963 & 0.981 & 0.946 & 0.870 & 0.828 & 50.07 & 0.996 \\
    \quad 0.25 & 0.100 & 0.920 & 0.960 & 0.923 & 0.771 & 0.724 & 46.72 & 0.992 \\
    \quad 0.5 & 0.148 & 0.826 & 0.909 & 0.879 & 0.666 & 0.610 & 43.33 & 0.986 \\
    \quad 1 & 0.202 & 0.675 & 0.823 & 0.804 & 0.533 & 0.471 & 40.62 & 0.977 \\
    \quad 0.5, not recomputed & 0.055 & 0.976 & 0.988 & 0.968 & 0.930 & 0.902 & 51.88 & 0.997 \\
    \multicolumn{9}{@{}l}{Shifted to the north (m)} \\
    \quad 8 & 0.129 & 0.867 & 0.933 & 0.881 & 0.845 & 0.758 & 44.50 & 0.989 \\
    \quad 16 & 0.184 & 0.732 & 0.864 & 0.803 & 0.771 & 0.649 & 41.46 & 0.982 \\
    \quad 32 & 0.249 & 0.508 & 0.749 & 0.716 & 0.687 & 0.540 & 38.82 & 0.974 \\
    \multicolumn{9}{@{}l}{Shifted to the east (m)} \\
    \quad 8 & 0.130 & 0.866 & 0.932 & 0.877 & 0.842 & 0.753 & 44.46 & 0.989 \\
    \quad 16 & 0.185 & 0.727 & 0.861 & 0.798 & 0.764 & 0.640 & 41.38 & 0.981 \\
    \quad 32 & 0.254 & 0.486 & 0.736 & 0.707 & 0.676 & 0.528 & 38.63 & 0.973 \\
    \multicolumn{9}{@{}l}{Lower resolution, block size (m)} \\
    \quad 16 & 0.098 & 0.923 & 0.961 & 0.889 & 0.863 & 0.778 & 46.87 & 0.991 \\
    \quad 32 & 0.167 & 0.778 & 0.883 & 0.768 & 0.769 & 0.624 & 42.28 & 0.982 \\
    \quad 64 & 0.255 & 0.485 & 0.701 & 0.626 & 0.663 & 0.475 & 38.62 & 0.971 \\
    \bottomrule
  \end{tabular*}
  \par\medskip
  \begin{tabular*}{\textwidth}{@{\extracolsep{\fill}}lccccccccc@{}}
    \toprule
    \multirow{2}{*}{Input} & \multicolumn{3}{c}{Slight flooding} & \multicolumn{3}{c}{Severe flooding} & \multicolumn{3}{c}{Extreme flooding} \\
    \cmidrule(lr){2-4} \cmidrule(lr){5-7} \cmidrule(lr){8-10}
     & Precision & Recall & RMSE & Precision & Recall & RMSE & Precision & Recall & RMSE \\
    \midrule
    TG-PFT & 0.870 & 0.795 & 0.135 & 0.815 & 0.819 & 0.205 & 0.957 & 0.940 & 0.417 \\
    \multicolumn{10}{@{}l}{Replaced by the mean} \\
    \quad DEM & 0.775 & 0.720 & 0.168 & 0.710 & 0.711 & 0.265 & 0.937 & 0.894 & 0.609 \\
    \quad Roughness length & 0.583 & 0.562 & 0.225 & 0.540 & 0.553 & 0.356 & 0.904 & 0.824 & 0.821 \\
    \quad Slope & 0.280 & 0.064 & 0.797 & 0.210 & 0.058 & 1.325 & 0.649 & 0.340 & 2.596 \\
    \quad Aspect & 0.350 & 0.344 & 0.266 & 0.308 & 0.254 & 0.526 & 0.893 & 0.438 & 2.194 \\
    \quad TWI & 0.305 & 0.152 & 0.394 & 0.257 & 0.160 & 0.690 & 0.766 & 0.387 & 2.260 \\
    \multicolumn{10}{@{}l}{Noisy DEM, standard deviation (m)} \\
    \quad 0.1 & 0.710 & 0.604 & 0.190 & 0.654 & 0.633 & 0.283 & 0.929 & 0.890 & 0.518 \\
    \quad 0.25 & 0.540 & 0.384 & 0.260 & 0.470 & 0.434 & 0.423 & 0.893 & 0.807 & 0.779 \\
    \quad 0.5 & 0.397 & 0.223 & 0.363 & 0.321 & 0.279 & 0.591 & 0.810 & 0.712 & 1.162 \\
    \quad 1 & 0.268 & 0.116 & 0.508 & 0.208 & 0.148 & 0.783 & 0.682 & 0.581 & 1.565 \\
    \quad 0.5, not recomputed & 0.855 & 0.783 & 0.144 & 0.797 & 0.796 & 0.219 & 0.951 & 0.934 & 0.426 \\
    \multicolumn{10}{@{}l}{Shifted to the north (m)} \\
    \quad 8 & 0.694 & 0.635 & 0.328 & 0.606 & 0.605 & 0.455 & 0.837 & 0.820 & 0.936 \\
    \quad 16 & 0.614 & 0.563 & 0.388 & 0.524 & 0.524 & 0.568 & 0.761 & 0.745 & 1.314 \\
    \quad 32 & 0.514 & 0.473 & 0.474 & 0.435 & 0.435 & 0.697 & 0.673 & 0.654 & 1.754 \\
    \multicolumn{10}{@{}l}{Shifted to the east (m)} \\
    \quad 8 & 0.685 & 0.627 & 0.330 & 0.598 & 0.598 & 0.457 & 0.835 & 0.818 & 0.941 \\
    \quad 16 & 0.600 & 0.549 & 0.391 & 0.511 & 0.512 & 0.574 & 0.759 & 0.739 & 1.332 \\
    \quad 32 & 0.494 & 0.456 & 0.490 & 0.417 & 0.417 & 0.721 & 0.667 & 0.644 & 1.802 \\
    \multicolumn{10}{@{}l}{Lower resolution, block size (m)} \\
    \quad 16 & 0.606 & 0.615 & 0.250 & 0.549 & 0.556 & 0.380 & 0.896 & 0.814 & 0.758 \\
    \quad 32 & 0.429 & 0.471 & 0.385 & 0.363 & 0.370 & 0.565 & 0.772 & 0.695 & 1.228 \\
    \quad 64 & 0.300 & 0.359 & 0.492 & 0.241 & 0.261 & 0.692 & 0.607 & 0.557 & 1.822 \\
    \bottomrule
  \end{tabular*}
\end{table*}

\subsection{How should the fine-grid topography be exploited as guidance in flood map downscaling?}
\label{subsec:supp_results_q2}

\Cref{tab:supp_q2_fusion_test,tab:supp_q2_body_test,tab:supp_q2_patch_test} give all eight metrics and the results at each level of flooding severity of the models in \cref{tab:q2_fusion,tab:q2_body,tab:q2_patch}, respectively, on the 100-year Return Period test set.
\Cref{tab:supp_q2_patch_test} also includes TG-PFT at $s = 2$, 4, 8, and 16 with the coarse-grid patch fixed at $64 \times 64$ cells.
\Cref{tab:supp_q2_fusion_val,tab:supp_q2_body_val,tab:supp_q2_patch_val} give the same on the validation splits.

\begin{table*}[t]
  \centering
  \small
  \caption{
  As \cref{tab:q2_fusion}, but with all eight metrics and the results at each level of flooding severity.
  }
  \label{tab:supp_q2_fusion_test}
  \begin{tabular*}{\textwidth}{@{\extracolsep{\fill}}lcccccccc@{}}
    \toprule
    Model & RMSE & NSE & Correlation $\rho$ & Precision & Recall & CSI & PSNR & SSIM \\
    \midrule
    TG-PFT & \textbf{0.062} & \textbf{0.982} & \textbf{0.991} & \textbf{0.970} & \textbf{0.929} & \textbf{0.903} & \textbf{50.82} & \textbf{0.996} \\
    \multicolumn{9}{@{}l}{Fine-grid topography fused only at} \\
    \quad Coarse and fine scales & \underline{0.073} & \underline{0.976} & \underline{0.988} & \underline{0.960} & \underline{0.917} & \underline{0.884} & \underline{49.43} & \underline{0.995} \\
    \quad Coarse scale & 0.079 & 0.971 & 0.986 & 0.958 & 0.909 & 0.874 & 48.76 & 0.994 \\
    \midrule
    w/o topographic guidance & 0.115 & 0.939 & 0.969 & 0.932 & 0.857 & 0.807 & 45.47 & 0.988 \\
    \bottomrule
  \end{tabular*}
  \par\medskip
  \begin{tabular*}{\textwidth}{@{\extracolsep{\fill}}lccccccccc@{}}
    \toprule
    \multirow{2}{*}{Model} & \multicolumn{3}{c}{Slight flooding} & \multicolumn{3}{c}{Severe flooding} & \multicolumn{3}{c}{Extreme flooding} \\
    \cmidrule(lr){2-4} \cmidrule(lr){5-7} \cmidrule(lr){8-10}
     & Precision & Recall & RMSE & Precision & Recall & RMSE & Precision & Recall & RMSE \\
    \midrule
    TG-PFT & \textbf{0.808} & \textbf{0.738} & \textbf{0.151} & \textbf{0.751} & \textbf{0.759} & \textbf{0.217} & \textbf{0.963} & \textbf{0.929} & \textbf{0.362} \\
    \multicolumn{10}{@{}l}{Fine-grid topography fused only at} \\
    \quad Coarse and fine scales & \underline{0.768} & \underline{0.701} & \underline{0.165} & \underline{0.713} & \underline{0.729} & \underline{0.243} & \underline{0.957} & \underline{0.914} & \underline{0.440} \\
    \quad Coarse scale & 0.748 & 0.678 & 0.184 & 0.692 & 0.699 & 0.269 & 0.952 & 0.906 & 0.473 \\
    \midrule
    w/o topographic guidance & 0.660 & 0.595 & 0.230 & 0.630 & 0.609 & 0.360 & 0.937 & 0.855 & 0.707 \\
    \bottomrule
  \end{tabular*}
\end{table*}

\begin{table*}[t]
  \centering
  \small
  \caption{
  As \cref{tab:supp_q2_fusion_test}, but on the validation split.
  }
  \label{tab:supp_q2_fusion_val}
  \begin{tabular*}{\textwidth}{@{\extracolsep{\fill}}lcccccccc@{}}
    \toprule
    Model & RMSE & NSE & Correlation $\rho$ & Precision & Recall & CSI & PSNR & SSIM \\
    \midrule
    TG-PFT & \textbf{0.054} & \textbf{0.977} & \textbf{0.988} & \textbf{0.970} & \textbf{0.933} & \textbf{0.907} & \textbf{51.88} & \textbf{0.997} \\
    \multicolumn{9}{@{}l}{Fine-grid topography fused only at} \\
    \quad Coarse and fine scales & \underline{0.068} & \underline{0.964} & \underline{0.982} & \underline{0.957} & \underline{0.914} & \underline{0.878} & \underline{50.12} & \underline{0.996} \\
    \quad Coarse scale & 0.071 & 0.960 & 0.980 & 0.953 & 0.906 & 0.867 & 49.73 & \underline{0.996} \\
    \midrule
    w/o topographic guidance & 0.096 & 0.927 & 0.963 & 0.927 & 0.854 & 0.800 & 47.11 & 0.992 \\
    \bottomrule
  \end{tabular*}
  \par\medskip
  \begin{tabular*}{\textwidth}{@{\extracolsep{\fill}}lccccccccc@{}}
    \toprule
    \multirow{2}{*}{Model} & \multicolumn{3}{c}{Slight flooding} & \multicolumn{3}{c}{Severe flooding} & \multicolumn{3}{c}{Extreme flooding} \\
    \cmidrule(lr){2-4} \cmidrule(lr){5-7} \cmidrule(lr){8-10}
     & Precision & Recall & RMSE & Precision & Recall & RMSE & Precision & Recall & RMSE \\
    \midrule
    TG-PFT & \textbf{0.870} & \textbf{0.795} & \textbf{0.135} & \textbf{0.815} & \textbf{0.819} & \textbf{0.205} & \textbf{0.957} & \textbf{0.940} & \textbf{0.417} \\
    \multicolumn{10}{@{}l}{Fine-grid topography fused only at} \\
    \quad Coarse and fine scales & \underline{0.809} & \underline{0.740} & \underline{0.166} & \underline{0.747} & \underline{0.752} & \underline{0.257} & \underline{0.941} & \underline{0.909} & \underline{0.534} \\
    \quad Coarse scale & 0.791 & 0.720 & 0.176 & 0.726 & 0.725 & 0.272 & 0.936 & 0.900 & 0.560 \\
    \midrule
    w/o topographic guidance & 0.706 & 0.643 & 0.212 & 0.659 & 0.630 & 0.349 & 0.920 & 0.840 & 0.771 \\
    \bottomrule
  \end{tabular*}
\end{table*}

\begin{table*}[t]
  \centering
  \small
  \caption{
  As \cref{tab:q2_body}, but with all eight metrics and the results at each level of flooding severity.
  }
  \label{tab:supp_q2_body_test}
  \begin{tabular*}{\textwidth}{@{\extracolsep{\fill}}lcccccccc@{}}
    \toprule
    Model & RMSE & NSE & Correlation $\rho$ & Precision & Recall & CSI & PSNR & SSIM \\
    \midrule
    TG-PFT & \textbf{0.062} & \textbf{0.982} & \textbf{0.991} & \textbf{0.970} & \textbf{0.929} & \textbf{0.903} & \textbf{50.82} & \textbf{0.996} \\
    PFT & 0.094 & 0.959 & 0.980 & 0.940 & 0.896 & 0.848 & 47.22 & 0.992 \\
    \midrule
    TG-SAT & \underline{0.075} & \underline{0.974} & \underline{0.987} & \underline{0.961} & \underline{0.912} & \underline{0.880} & \underline{49.22} & \underline{0.994} \\
    SAT & 0.104 & 0.951 & 0.975 & 0.936 & 0.882 & 0.832 & 46.40 & 0.990 \\
    \bottomrule
  \end{tabular*}
  \par\medskip
  \begin{tabular*}{\textwidth}{@{\extracolsep{\fill}}lccccccccc@{}}
    \toprule
    \multirow{2}{*}{Model} & \multicolumn{3}{c}{Slight flooding} & \multicolumn{3}{c}{Severe flooding} & \multicolumn{3}{c}{Extreme flooding} \\
    \cmidrule(lr){2-4} \cmidrule(lr){5-7} \cmidrule(lr){8-10}
     & Precision & Recall & RMSE & Precision & Recall & RMSE & Precision & Recall & RMSE \\
    \midrule
    TG-PFT & \textbf{0.808} & \textbf{0.738} & \textbf{0.151} & \textbf{0.751} & \textbf{0.759} & \textbf{0.217} & \textbf{0.963} & \textbf{0.929} & \textbf{0.362} \\
    PFT & 0.681 & 0.634 & 0.199 & 0.630 & 0.667 & 0.290 & 0.948 & 0.876 & 0.582 \\
    \midrule
    TG-SAT & \underline{0.768} & \underline{0.692} & \underline{0.166} & \underline{0.715} & \underline{0.722} & \underline{0.247} & \underline{0.956} & \underline{0.912} & \underline{0.452} \\
    SAT & 0.658 & 0.606 & 0.205 & 0.619 & 0.642 & 0.307 & 0.943 & 0.866 & 0.649 \\
    \bottomrule
  \end{tabular*}
\end{table*}

\begin{table*}[t]
  \centering
  \small
  \caption{
  As \cref{tab:supp_q2_body_test}, but on the validation split.
  }
  \label{tab:supp_q2_body_val}
  \begin{tabular*}{\textwidth}{@{\extracolsep{\fill}}lcccccccc@{}}
    \toprule
    Model & RMSE & NSE & Correlation $\rho$ & Precision & Recall & CSI & PSNR & SSIM \\
    \midrule
    TG-PFT & \textbf{0.054} & \textbf{0.977} & \textbf{0.988} & \textbf{0.970} & \textbf{0.933} & \textbf{0.907} & \textbf{51.88} & \textbf{0.997} \\
    PFT & 0.081 & 0.947 & 0.973 & 0.934 & 0.892 & 0.839 & 48.51 & 0.994 \\
    \midrule
    TG-SAT & \underline{0.070} & \underline{0.961} & \underline{0.980} & \underline{0.956} & \underline{0.906} & \underline{0.870} & \underline{49.79} & \underline{0.996} \\
    SAT & 0.091 & 0.934 & 0.966 & 0.930 & 0.869 & 0.816 & 47.52 & 0.993 \\
    \bottomrule
  \end{tabular*}
  \par\medskip
  \begin{tabular*}{\textwidth}{@{\extracolsep{\fill}}lccccccccc@{}}
    \toprule
    \multirow{2}{*}{Model} & \multicolumn{3}{c}{Slight flooding} & \multicolumn{3}{c}{Severe flooding} & \multicolumn{3}{c}{Extreme flooding} \\
    \cmidrule(lr){2-4} \cmidrule(lr){5-7} \cmidrule(lr){8-10}
     & Precision & Recall & RMSE & Precision & Recall & RMSE & Precision & Recall & RMSE \\
    \midrule
    TG-PFT & \textbf{0.870} & \textbf{0.795} & \textbf{0.135} & \textbf{0.815} & \textbf{0.819} & \textbf{0.205} & \textbf{0.957} & \textbf{0.940} & \textbf{0.417} \\
    PFT & 0.726 & 0.678 & 0.192 & 0.663 & 0.689 & 0.295 & 0.931 & 0.865 & 0.653 \\
    \midrule
    TG-SAT & \underline{0.809} & \underline{0.728} & \underline{0.166} & \underline{0.748} & \underline{0.747} & \underline{0.260} & \underline{0.940} & \underline{0.907} & \underline{0.556} \\
    SAT & 0.701 & 0.639 & 0.198 & 0.641 & 0.655 & 0.314 & 0.927 & 0.844 & 0.744 \\
    \bottomrule
  \end{tabular*}
\end{table*}

\begin{table*}[t]
  \centering
  \small
  \caption{
  As \cref{tab:q2_patch}, but with all eight metrics, the results at each level of flooding severity, and the coarse-grid patch of $64 \times 64$ cells.
  }
  \label{tab:supp_q2_patch_test}
  \begin{tabular*}{\textwidth}{@{\extracolsep{\fill}}lcccccccc@{}}
    \toprule
    $s$ & RMSE & NSE & Correlation $\rho$ & Precision & Recall & CSI & PSNR & SSIM \\
    \midrule
    \rlap{Coarse-grid patch of $64 \times 64$ cells} & & & & & & & & \\
    \quad 2 & 0.074 & 0.975 & 0.987 & 0.963 & 0.930 & 0.898 & 49.30 & 0.996 \\
    \quad 4 & 0.074 & 0.975 & 0.987 & 0.967 & 0.919 & 0.890 & 49.29 & 0.995 \\
    \quad 8 & 0.062 & 0.982 & 0.991 & 0.970 & 0.929 & 0.903 & 50.82 & 0.996 \\
    \quad 16 & \textbf{0.053} & \textbf{0.987} & \textbf{0.994} & \textbf{0.974} & \textbf{0.941} & \textbf{0.917} & \textbf{52.26} & \textbf{0.997} \\
    \midrule
    \rlap{Fine-grid patch of $512 \times 512$ cells} & & & & & & & & \\
    \quad 4 & \textbf{0.048} & \textbf{0.990} & \textbf{0.995} & \textbf{0.981} & \textbf{0.944} & \textbf{0.927} & \textbf{53.13} & \textbf{0.998} \\
    \quad 8 & 0.062 & 0.982 & 0.991 & 0.970 & 0.929 & 0.903 & 50.82 & 0.996 \\
    \quad 16 & 0.070 & 0.977 & 0.989 & 0.959 & 0.925 & 0.890 & 49.77 & 0.995 \\
    \midrule
    \rlap{Fine-grid patch of $512 \times 512$ cells, coarse scale only} & & & & & & & & \\
    \quad 4 & \textbf{0.055} & \textbf{0.986} & \textbf{0.993} & \textbf{0.976} & \textbf{0.936} & \textbf{0.915} & \textbf{51.94} & \textbf{0.997} \\
    \quad 8 & 0.079 & 0.971 & 0.986 & 0.958 & 0.909 & 0.874 & 48.76 & 0.994 \\
    \quad 16 & 0.112 & 0.943 & 0.971 & 0.931 & 0.877 & 0.823 & 45.75 & 0.990 \\
    \bottomrule
  \end{tabular*}
  \par\medskip
  \begin{tabular*}{\textwidth}{@{\extracolsep{\fill}}lccccccccc@{}}
    \toprule
    \multirow{2}{*}{$s$} & \multicolumn{3}{c}{Slight flooding} & \multicolumn{3}{c}{Severe flooding} & \multicolumn{3}{c}{Extreme flooding} \\
    \cmidrule(lr){2-4} \cmidrule(lr){5-7} \cmidrule(lr){8-10}
     & Precision & Recall & RMSE & Precision & Recall & RMSE & Precision & Recall & RMSE \\
    \midrule
    \rlap{Coarse-grid patch of $64 \times 64$ cells} & & & & & & & & & \\
    \quad 2 & 0.793 & 0.722 & 0.159 & 0.730 & 0.746 & 0.252 & 0.948 & 0.927 & 0.454 \\
    \quad 4 & 0.799 & 0.719 & 0.161 & 0.751 & 0.750 & 0.246 & 0.958 & 0.924 & 0.450 \\
    \quad 8 & 0.808 & 0.738 & 0.151 & 0.751 & 0.759 & 0.217 & 0.963 & 0.929 & 0.362 \\
    \quad 16 & \textbf{0.837} & \textbf{0.774} & \textbf{0.133} & \textbf{0.786} & \textbf{0.790} & \textbf{0.189} & \textbf{0.965} & \textbf{0.943} & \textbf{0.299} \\
    \midrule
    \rlap{Fine-grid patch of $512 \times 512$ cells} & & & & & & & & & \\
    \quad 4 & \textbf{0.869} & \textbf{0.796} & \textbf{0.115} & \textbf{0.824} & \textbf{0.831} & \textbf{0.164} & \textbf{0.976} & \textbf{0.952} & \textbf{0.282} \\
    \quad 8 & 0.808 & 0.738 & 0.151 & 0.751 & 0.759 & 0.217 & 0.963 & 0.929 & 0.362 \\
    \quad 16 & 0.780 & 0.720 & 0.169 & 0.731 & 0.738 & 0.247 & 0.951 & 0.926 & 0.406 \\
    \midrule
    \rlap{Fine-grid patch of $512 \times 512$ cells, coarse scale only} & & & & & & & & & \\
    \quad 4 & \textbf{0.838} & \textbf{0.764} & \textbf{0.132} & \textbf{0.791} & \textbf{0.794} & \textbf{0.193} & \textbf{0.970} & \textbf{0.941} & \textbf{0.328} \\
    \quad 8 & 0.748 & 0.678 & 0.184 & 0.692 & 0.699 & 0.269 & 0.952 & 0.906 & 0.473 \\
    \quad 16 & 0.661 & 0.606 & 0.240 & 0.623 & 0.622 & 0.357 & 0.930 & 0.869 & 0.672 \\
    \bottomrule
  \end{tabular*}
\end{table*}

\begin{table*}[t]
  \centering
  \small
  \caption{
  As \cref{tab:supp_q2_patch_test}, but on the validation splits.
  With the coarse-grid patch of $64 \times 64$ cells, the validation split differs between the downscaling factors, as described in \cref{subsec:supp_datasets}.
  }
  \label{tab:supp_q2_patch_val}
  \begin{tabular*}{\textwidth}{@{\extracolsep{\fill}}lcccccccc@{}}
    \toprule
    $s$ & RMSE & NSE & Correlation $\rho$ & Precision & Recall & CSI & PSNR & SSIM \\
    \midrule
    \rlap{Coarse-grid patch of $64 \times 64$ cells} & & & & & & & & \\
    \quad 2 & 0.056 & 0.973 & 0.987 & 0.954 & 0.924 & 0.884 & 51.72 & 0.997 \\
    \quad 4 & 0.073 & 0.956 & 0.978 & 0.957 & 0.901 & 0.866 & 49.50 & 0.996 \\
    \quad 8 & 0.054 & 0.977 & 0.988 & 0.970 & 0.933 & 0.907 & 51.88 & 0.997 \\
    \quad 16 & \textbf{0.039} & \textbf{0.987} & \textbf{0.994} & \textbf{0.978} & \textbf{0.946} & \textbf{0.926} & \textbf{54.95} & \textbf{0.999} \\
    \midrule
    \rlap{Fine-grid patch of $512 \times 512$ cells} & & & & & & & & \\
    \quad 4 & \textbf{0.046} & \textbf{0.983} & \textbf{0.992} & \textbf{0.976} & \textbf{0.939} & \textbf{0.918} & \textbf{53.52} & \textbf{0.998} \\
    \quad 8 & 0.054 & 0.977 & 0.988 & 0.970 & 0.933 & 0.907 & 51.88 & 0.997 \\
    \quad 16 & 0.060 & 0.971 & 0.986 & 0.964 & 0.924 & 0.894 & 51.17 & 0.997 \\
    \midrule
    \rlap{Fine-grid patch of $512 \times 512$ cells, coarse scale only} & & & & & & & & \\
    \quad 4 & \textbf{0.053} & \textbf{0.977} & \textbf{0.989} & \textbf{0.970} & \textbf{0.928} & \textbf{0.903} & \textbf{52.18} & \textbf{0.997} \\
    \quad 8 & 0.071 & 0.960 & 0.980 & 0.953 & 0.906 & 0.867 & 49.73 & 0.996 \\
    \quad 16 & 0.096 & 0.927 & 0.963 & 0.933 & 0.868 & 0.817 & 47.08 & 0.993 \\
    \bottomrule
  \end{tabular*}
  \par\medskip
  \begin{tabular*}{\textwidth}{@{\extracolsep{\fill}}lccccccccc@{}}
    \toprule
    \multirow{2}{*}{$s$} & \multicolumn{3}{c}{Slight flooding} & \multicolumn{3}{c}{Severe flooding} & \multicolumn{3}{c}{Extreme flooding} \\
    \cmidrule(lr){2-4} \cmidrule(lr){5-7} \cmidrule(lr){8-10}
     & Precision & Recall & RMSE & Precision & Recall & RMSE & Precision & Recall & RMSE \\
    \midrule
    \rlap{Coarse-grid patch of $64 \times 64$ cells} & & & & & & & & & \\
    \quad 2 & 0.808 & 0.746 & 0.155 & 0.736 & 0.758 & 0.244 & 0.938 & 0.919 & 0.431 \\
    \quad 4 & 0.812 & 0.729 & 0.164 & 0.750 & 0.745 & 0.265 & 0.941 & 0.901 & 0.594 \\
    \quad 8 & 0.870 & 0.795 & 0.135 & 0.815 & 0.819 & 0.205 & 0.957 & 0.940 & 0.417 \\
    \quad 16 & \textbf{0.897} & \textbf{0.830} & \textbf{0.116} & \textbf{0.846} & \textbf{0.850} & \textbf{0.165} & \textbf{0.964} & \textbf{0.955} & \textbf{0.289} \\
    \midrule
    \rlap{Fine-grid patch of $512 \times 512$ cells} & & & & & & & & & \\
    \quad 4 & \textbf{0.886} & \textbf{0.813} & \textbf{0.117} & \textbf{0.835} & \textbf{0.837} & \textbf{0.181} & \textbf{0.964} & \textbf{0.948} & \textbf{0.354} \\
    \quad 8 & 0.870 & 0.795 & 0.135 & 0.815 & 0.819 & 0.205 & 0.957 & 0.940 & 0.417 \\
    \quad 16 & 0.838 & 0.767 & 0.145 & 0.780 & 0.785 & 0.226 & 0.950 & 0.925 & 0.471 \\
    \midrule
    \rlap{Fine-grid patch of $512 \times 512$ cells, coarse scale only} & & & & & & & & & \\
    \quad 4 & \textbf{0.855} & \textbf{0.781} & \textbf{0.133} & \textbf{0.798} & \textbf{0.798} & \textbf{0.209} & \textbf{0.956} & \textbf{0.933} & \textbf{0.420} \\
    \quad 8 & 0.791 & 0.720 & 0.176 & 0.726 & 0.725 & 0.272 & 0.936 & 0.900 & 0.560 \\
    \quad 16 & 0.718 & 0.653 & 0.205 & 0.663 & 0.654 & 0.331 & 0.923 & 0.850 & 0.782 \\
    \bottomrule
  \end{tabular*}
\end{table*}

\subsection{Does topographic guidance improve out-of-distribution generalization and cross-catchment transferability in flood map downscaling?}
\label{subsec:supp_results_q3}

\Cref{tab:supp_q3_magnitude,tab:supp_q3_magnitude_levels} give all eight metrics and the results at each level of flooding severity for the heavier rainfall of \cref{tab:q3_flood}, together with the rainfall multiplied by 1.25 and 2 and the 1000-year Return Period test set.
\Cref{tab:supp_q3_pattern,tab:supp_q3_gabrielle} give the same for the unseen rainfall patterns and for Cyclone Gabrielle.
\Cref{tab:supp_q3_catchment,tab:supp_q3_catchment_levels} give the same for \cref{tab:q3_catchment}, together with the validation split of the P\={o}rangahau catchment.

\begin{table*}[t]
  \centering
  \small
  \caption{
  Performance of TG-PFT, the model w/o topographic guidance from \cref{tab:q1_retrained}, and the bicubic interpolation on the 1000-year Return Period, 48-h rainfall multiplied by different factors and on the 1000-year Return Period test set in the Gisborne catchments at $s = 8$.
  The percentages in brackets are defined in \cref{subsec:supp_rainfall}.
  $^\dagger$Training and validation scenario.
  }
  \label{tab:supp_q3_magnitude}
  \begin{tabular*}{\textwidth}{@{\extracolsep{\fill}}lcccccccc@{}}
    \toprule
    Model & RMSE & NSE & Correlation $\rho$ & Precision & Recall & CSI & PSNR & SSIM \\
    \midrule
    \rlap{1000-year Return Period, 48-h rainfall $\times$1$^\dagger$} & & & & & & & & \\
    \quad Bicubic interpolation & 0.684 & $-$0.487 & 0.422 & 0.476 & 0.715 & 0.400 & 30.04 & 0.932 \\
    \quad w/o topographic guidance & 0.123 & 0.952 & 0.976 & 0.941 & 0.866 & 0.821 & 44.93 & 0.986 \\
    \quad TG-PFT & 0.057 & 0.990 & 0.995 & 0.979 & 0.943 & 0.925 & 51.62 & 0.996 \\
    \rlap{1000-year Return Period, 48-h rainfall $\times$1.25 (19\%)} & & & & & & & & \\
    \quad Bicubic interpolation & 0.734 & $-$0.380 & 0.475 & 0.495 & 0.755 & 0.427 & 29.45 & 0.927 \\
    \quad w/o topographic guidance & 0.155 & 0.939 & 0.969 & 0.931 & 0.856 & 0.805 & 42.98 & 0.982 \\
    \quad TG-PFT & 0.091 & 0.979 & 0.989 & 0.968 & 0.929 & 0.901 & 47.57 & 0.994 \\
    \rlap{1000-year Return Period, 48-h rainfall $\times$1.5 (31\%)} & & & & & & & & \\
    \quad Bicubic interpolation & 0.766 & $-$0.262 & 0.519 & 0.508 & 0.778 & 0.444 & 29.12 & 0.923 \\
    \quad w/o topographic guidance & 0.184 & 0.927 & 0.963 & 0.927 & 0.851 & 0.798 & 41.52 & 0.979 \\
    \quad TG-PFT & 0.123 & 0.968 & 0.984 & 0.965 & 0.921 & 0.891 & 45.02 & 0.992 \\
    \rlap{1000-year Return Period, 48-h rainfall $\times$2 (46\%)} & & & & & & & & \\
    \quad Bicubic interpolation & 0.805 & $-$0.066 & 0.585 & 0.524 & 0.801 & 0.464 & 28.73 & 0.918 \\
    \quad w/o topographic guidance & 0.234 & 0.910 & 0.955 & 0.925 & 0.841 & 0.787 & 39.47 & 0.974 \\
    \quad TG-PFT & 0.174 & 0.950 & 0.977 & 0.964 & 0.907 & 0.877 & 42.02 & 0.989 \\
    \rlap{1000-year Return Period, 48-h rainfall $\times$3 (60\%)} & & & & & & & & \\
    \quad Bicubic interpolation & 0.850 & 0.188 & 0.671 & 0.539 & 0.821 & 0.483 & 28.34 & 0.909 \\
    \quad w/o topographic guidance & 0.329 & 0.878 & 0.942 & 0.927 & 0.825 & 0.775 & 36.58 & 0.966 \\
    \quad TG-PFT & 0.262 & 0.923 & 0.967 & 0.967 & 0.886 & 0.860 & 38.54 & 0.985 \\
    \midrule
    \rlap{1000-year Return Period test set (2\%)} & & & & & & & & \\
    \quad Bicubic interpolation & 0.705 & $-$0.616 & 0.400 & 0.457 & 0.719 & 0.388 & 29.79 & 0.930 \\
    \quad w/o topographic guidance & 0.127 & 0.948 & 0.974 & 0.934 & 0.863 & 0.814 & 44.69 & 0.986 \\
    \quad TG-PFT & 0.068 & 0.985 & 0.993 & 0.970 & 0.934 & 0.908 & 50.12 & 0.995 \\
    \bottomrule
  \end{tabular*}
\end{table*}

\begin{table*}[t]
  \centering
  \small
  \caption{
  As \cref{tab:supp_q3_magnitude}, but at each level of flooding severity.
  The non-flooding level is omitted.
  }
  \label{tab:supp_q3_magnitude_levels}
  \begin{tabular*}{\textwidth}{@{\extracolsep{\fill}}lccccccccc@{}}
    \toprule
    \multirow{2}{*}{Model} & \multicolumn{3}{c}{Slight flooding} & \multicolumn{3}{c}{Severe flooding} & \multicolumn{3}{c}{Extreme flooding} \\
    \cmidrule(lr){2-4} \cmidrule(lr){5-7} \cmidrule(lr){8-10}
     & Precision & Recall & RMSE & Precision & Recall & RMSE & Precision & Recall & RMSE \\
    \midrule
    \rlap{1000-year Return Period, 48-h rainfall $\times$1$^\dagger$} & & & & & & & & & \\
    \quad Bicubic interpolation & 0.149 & 0.280 & 1.279 & 0.132 & 0.226 & 1.453 & 0.442 & 0.541 & 2.439 \\
    \quad w/o topographic guidance & 0.669 & 0.588 & 0.215 & 0.658 & 0.632 & 0.342 & 0.949 & 0.881 & 0.675 \\
    \quad TG-PFT & 0.854 & 0.763 & 0.131 & 0.817 & 0.819 & 0.187 & 0.973 & 0.960 & 0.298 \\
    \rlap{1000-year Return Period, 48-h rainfall $\times$1.25 (19\%)} & & & & & & & & & \\
    \quad Bicubic interpolation & 0.141 & 0.269 & 1.367 & 0.135 & 0.232 & 1.536 & 0.484 & 0.621 & 2.416 \\
    \quad w/o topographic guidance & 0.579 & 0.508 & 0.260 & 0.531 & 0.521 & 0.410 & 0.928 & 0.856 & 0.784 \\
    \quad TG-PFT & 0.743 & 0.657 & 0.183 & 0.652 & 0.662 & 0.279 & 0.949 & 0.928 & 0.451 \\
    \rlap{1000-year Return Period, 48-h rainfall $\times$1.5 (31\%)} & & & & & & & & & \\
    \quad Bicubic interpolation & 0.138 & 0.265 & 1.410 & 0.132 & 0.229 & 1.585 & 0.515 & 0.670 & 2.391 \\
    \quad w/o topographic guidance & 0.541 & 0.466 & 0.283 & 0.475 & 0.474 & 0.447 & 0.919 & 0.847 & 0.887 \\
    \quad TG-PFT & 0.701 & 0.609 & 0.207 & 0.587 & 0.598 & 0.325 & 0.939 & 0.914 & 0.589 \\
    \rlap{1000-year Return Period, 48-h rainfall $\times$2 (46\%)} & & & & & & & & & \\
    \quad Bicubic interpolation & 0.134 & 0.262 & 1.446 & 0.129 & 0.229 & 1.642 & 0.557 & 0.727 & 2.356 \\
    \quad w/o topographic guidance & 0.497 & 0.412 & 0.301 & 0.426 & 0.431 & 0.482 & 0.920 & 0.842 & 1.058 \\
    \quad TG-PFT & 0.660 & 0.554 & 0.227 & 0.530 & 0.543 & 0.372 & 0.939 & 0.902 & 0.793 \\
    \rlap{1000-year Return Period, 48-h rainfall $\times$3 (60\%)} & & & & & & & & & \\
    \quad Bicubic interpolation & 0.130 & 0.259 & 1.454 & 0.125 & 0.229 & 1.688 & 0.603 & 0.780 & 2.318 \\
    \quad w/o topographic guidance & 0.453 & 0.350 & 0.317 & 0.386 & 0.391 & 0.517 & 0.929 & 0.839 & 1.374 \\
    \quad TG-PFT & 0.619 & 0.484 & 0.248 & 0.484 & 0.497 & 0.414 & 0.948 & 0.890 & 1.101 \\
    \midrule
    \rlap{1000-year Return Period test set (2\%)} & & & & & & & & & \\
    \quad Bicubic interpolation & 0.143 & 0.284 & 1.295 & 0.129 & 0.231 & 1.459 & 0.418 & 0.532 & 2.426 \\
    \quad w/o topographic guidance & 0.630 & 0.566 & 0.235 & 0.615 & 0.593 & 0.362 & 0.942 & 0.870 & 0.690 \\
    \quad TG-PFT & 0.794 & 0.725 & 0.159 & 0.750 & 0.751 & 0.225 & 0.964 & 0.942 & 0.346 \\
    \bottomrule
  \end{tabular*}
\end{table*}

\begin{table*}[t]
  \centering
  \small
  \caption{
  Performance of TG-PFT, the model w/o topographic guidance from \cref{tab:q1_retrained}, and the bicubic interpolation on the 100-year Return Period, 48-h rainfall with one and two peaks in the Gisborne catchments at $s = 8$.
  Results are computed over all cells within the AOI in the upper part and within each level of flooding severity, except the non-flooding level, in the lower part.
  $^\dagger$Training and validation scenario.
  }
  \label{tab:supp_q3_pattern}
  \begin{tabular*}{\textwidth}{@{\extracolsep{\fill}}lcccccccc@{}}
    \toprule
    Model & RMSE & NSE & Correlation $\rho$ & Precision & Recall & CSI & PSNR & SSIM \\
    \midrule
    \rlap{100-year Return Period, 48-h rainfall, one peak$^\dagger$} & & & & & & & & \\
    \quad Bicubic interpolation & 0.577 & $-$0.499 & 0.354 & 0.440 & 0.625 & 0.348 & 31.47 & 0.940 \\
    \quad w/o topographic guidance & 0.108 & 0.947 & 0.973 & 0.940 & 0.860 & 0.816 & 46.00 & 0.988 \\
    \quad TG-PFT & 0.051 & 0.988 & 0.994 & 0.979 & 0.940 & 0.922 & 52.62 & 0.997 \\
    \rlap{100-year Return Period, 48-h rainfall, two peaks, 1:1} & & & & & & & & \\
    \quad Bicubic interpolation & 0.512 & $-$0.343 & 0.365 & 0.426 & 0.596 & 0.331 & 32.50 & 0.940 \\
    \quad w/o topographic guidance & 0.173 & 0.846 & 0.930 & 0.860 & 0.840 & 0.739 & 41.90 & 0.983 \\
    \quad TG-PFT & 0.146 & 0.890 & 0.954 & 0.893 & 0.919 & 0.828 & 43.38 & 0.991 \\
    \rlap{100-year Return Period, 48-h rainfall, two peaks, 2:1} & & & & & & & & \\
    \quad Bicubic interpolation & 0.576 & $-$0.547 & 0.348 & 0.419 & 0.616 & 0.332 & 31.49 & 0.935 \\
    \quad w/o topographic guidance & 0.178 & 0.853 & 0.928 & 0.871 & 0.823 & 0.734 & 41.71 & 0.982 \\
    \quad TG-PFT & 0.150 & 0.896 & 0.951 & 0.905 & 0.896 & 0.819 & 43.21 & 0.990 \\
    \bottomrule
  \end{tabular*}
  \par\medskip
  \begin{tabular*}{\textwidth}{@{\extracolsep{\fill}}lccccccccc@{}}
    \toprule
    \multirow{2}{*}{Model} & \multicolumn{3}{c}{Slight flooding} & \multicolumn{3}{c}{Severe flooding} & \multicolumn{3}{c}{Extreme flooding} \\
    \cmidrule(lr){2-4} \cmidrule(lr){5-7} \cmidrule(lr){8-10}
     & Precision & Recall & RMSE & Precision & Recall & RMSE & Precision & Recall & RMSE \\
    \midrule
    \rlap{100-year Return Period, 48-h rainfall, one peak$^\dagger$} & & & & & & & & & \\
    \quad Bicubic interpolation & 0.150 & 0.273 & 1.081 & 0.127 & 0.203 & 1.259 & 0.363 & 0.393 & 2.468 \\
    \quad w/o topographic guidance & 0.697 & 0.617 & 0.203 & 0.680 & 0.646 & 0.332 & 0.945 & 0.870 & 0.681 \\
    \quad TG-PFT & 0.867 & 0.782 & 0.123 & 0.828 & 0.830 & 0.178 & 0.971 & 0.955 & 0.302 \\
    \rlap{100-year Return Period, 48-h rainfall, two peaks, 1:1} & & & & & & & & & \\
    \quad Bicubic interpolation & 0.152 & 0.269 & 0.936 & 0.128 & 0.190 & 1.105 & 0.348 & 0.369 & 2.464 \\
    \quad w/o topographic guidance & 0.566 & 0.513 & 0.439 & 0.486 & 0.471 & 0.605 & 0.792 & 0.824 & 1.014 \\
    \quad TG-PFT & 0.687 & 0.630 & 0.421 & 0.574 & 0.585 & 0.565 & 0.811 & 0.912 & 0.790 \\
    \rlap{100-year Return Period, 48-h rainfall, two peaks, 2:1} & & & & & & & & & \\
    \quad Bicubic interpolation & 0.147 & 0.271 & 1.060 & 0.136 & 0.219 & 1.212 & 0.330 & 0.376 & 2.420 \\
    \quad w/o topographic guidance & 0.519 & 0.472 & 0.424 & 0.434 & 0.419 & 0.596 & 0.821 & 0.789 & 0.990 \\
    \quad TG-PFT & 0.639 & 0.587 & 0.397 & 0.523 & 0.528 & 0.540 & 0.842 & 0.870 & 0.786 \\
    \bottomrule
  \end{tabular*}
\end{table*}

\begin{table*}[t]
  \centering
  \small
  \caption{
  Performance of TG-PFT, the model w/o topographic guidance from \cref{tab:q1_retrained}, and the bicubic interpolation on Cyclone Gabrielle in the Gisborne catchments at $s = 8$.
  Results are computed over all cells within the AOI in the upper part and within each level of flooding severity, except the non-flooding level, in the lower part.
  }
  \label{tab:supp_q3_gabrielle}
  \begin{tabular*}{\textwidth}{@{\extracolsep{\fill}}lcccccccc@{}}
    \toprule
    Model & RMSE & NSE & Correlation $\rho$ & Precision & Recall & CSI & PSNR & SSIM \\
    \midrule
    Bicubic interpolation & 0.619 & $-$2.191 & 0.227 & 0.309 & 0.595 & 0.255 & 30.87 & 0.943 \\
    w/o topographic guidance & 0.177 & 0.740 & 0.872 & 0.828 & 0.819 & 0.700 & 41.76 & 0.986 \\
    TG-PFT & 0.154 & 0.804 & 0.905 & 0.857 & 0.878 & 0.766 & 42.98 & 0.990 \\
    \bottomrule
  \end{tabular*}
  \par\medskip
  \begin{tabular*}{\textwidth}{@{\extracolsep{\fill}}lccccccccc@{}}
    \toprule
    \multirow{2}{*}{Model} & \multicolumn{3}{c}{Slight flooding} & \multicolumn{3}{c}{Severe flooding} & \multicolumn{3}{c}{Extreme flooding} \\
    \cmidrule(lr){2-4} \cmidrule(lr){5-7} \cmidrule(lr){8-10}
     & Precision & Recall & RMSE & Precision & Recall & RMSE & Precision & Recall & RMSE \\
    \midrule
    Bicubic interpolation & 0.111 & 0.253 & 1.248 & 0.103 & 0.206 & 1.470 & 0.204 & 0.331 & 2.482 \\
    w/o topographic guidance & 0.478 & 0.475 & 0.472 & 0.384 & 0.416 & 0.691 & 0.777 & 0.732 & 1.214 \\
    TG-PFT & 0.568 & 0.569 & 0.413 & 0.455 & 0.510 & 0.616 & 0.803 & 0.802 & 1.056 \\
    \bottomrule
  \end{tabular*}
\end{table*}

\begin{table*}[t]
  \centering
  \small
  \caption{
  Performance of TG-PFT, the model w/o topographic guidance, and the bicubic interpolation on the 100-year Return Period test set, Cyclone Gabrielle, and the validation split of the P\={o}rangahau catchment at $s = 8$.
  Zero-shot is defined as in \cref{tab:q3_catchment}.
  }
  \label{tab:supp_q3_catchment}
  \begin{tabular*}{\textwidth}{@{\extracolsep{\fill}}lcccccccc@{}}
    \toprule
    Model & RMSE & NSE & Correlation $\rho$ & Precision & Recall & CSI & PSNR & SSIM \\
    \midrule
    \rlap{100-year Return Period test set} & & & & & & & & \\
    \quad Bicubic interpolation & 0.432 & $-$0.472 & 0.345 & 0.321 & 0.559 & 0.256 & 29.93 & 0.928 \\
    \quad w/o topographic guidance, zero-shot & 0.274 & 0.411 & 0.644 & 0.659 & 0.413 & 0.340 & 33.90 & 0.956 \\
    \quad TG-PFT, zero-shot & 0.173 & 0.766 & 0.875 & 0.814 & 0.640 & 0.559 & 37.91 & 0.975 \\
    \quad w/o topographic guidance, fine-tuned & 0.114 & 0.897 & 0.947 & 0.881 & 0.746 & 0.678 & 41.48 & 0.979 \\
    \quad TG-PFT, fine-tuned & 0.057 & 0.974 & 0.987 & 0.942 & 0.895 & 0.848 & 47.47 & 0.994 \\
    \quad w/o topographic guidance, from scratch & 0.105 & 0.913 & 0.956 & 0.893 & 0.789 & 0.721 & 42.21 & 0.983 \\
    \quad TG-PFT, from scratch & 0.062 & 0.970 & 0.985 & 0.931 & 0.895 & 0.840 & 46.86 & 0.993 \\
    \rlap{Cyclone Gabrielle} & & & & & & & & \\
    \quad Bicubic interpolation & 0.446 & $-$1.433 & 0.279 & 0.239 & 0.579 & 0.204 & 30.30 & 0.931 \\
    \quad w/o topographic guidance, zero-shot & 0.240 & 0.294 & 0.574 & 0.579 & 0.432 & 0.329 & 35.67 & 0.964 \\
    \quad TG-PFT, zero-shot & 0.197 & 0.524 & 0.768 & 0.687 & 0.677 & 0.517 & 37.39 & 0.976 \\
    \quad w/o topographic guidance, fine-tuned & 0.142 & 0.754 & 0.874 & 0.800 & 0.738 & 0.623 & 40.24 & 0.982 \\
    \quad TG-PFT, fine-tuned & 0.119 & 0.827 & 0.916 & 0.834 & 0.874 & 0.745 & 41.78 & 0.989 \\
    \quad w/o topographic guidance, from scratch & 0.144 & 0.748 & 0.875 & 0.807 & 0.786 & 0.661 & 40.14 & 0.985 \\
    \quad TG-PFT, from scratch & 0.118 & 0.829 & 0.918 & 0.833 & 0.881 & 0.749 & 41.84 & 0.989 \\
    \rlap{Validation split} & & & & & & & & \\
    \quad Bicubic interpolation & 0.325 & $-$0.402 & 0.330 & 0.301 & 0.520 & 0.236 & 33.10 & 0.948 \\
    \quad w/o topographic guidance, zero-shot & 0.220 & 0.354 & 0.599 & 0.614 & 0.394 & 0.316 & 36.46 & 0.966 \\
    \quad TG-PFT, zero-shot & 0.165 & 0.637 & 0.804 & 0.727 & 0.647 & 0.521 & 38.97 & 0.977 \\
    \quad w/o topographic guidance, fine-tuned & 0.098 & 0.871 & 0.934 & 0.882 & 0.750 & 0.682 & 43.46 & 0.986 \\
    \quad TG-PFT, fine-tuned & 0.054 & 0.961 & 0.980 & 0.945 & 0.891 & 0.848 & 48.67 & 0.996 \\
    \quad w/o topographic guidance, from scratch & 0.089 & 0.894 & 0.946 & 0.895 & 0.795 & 0.727 & 44.31 & 0.989 \\
    \quad TG-PFT, from scratch & 0.062 & 0.949 & 0.974 & 0.943 & 0.886 & 0.841 & 47.46 & 0.995 \\
    \bottomrule
  \end{tabular*}
\end{table*}

\begin{table*}[t]
  \centering
  \small
  \setlength{\tabcolsep}{5pt}
  \caption{
  As \cref{tab:supp_q3_catchment}, but at each level of flooding severity.
  The non-flooding level is omitted.
  }
  \label{tab:supp_q3_catchment_levels}
  \begin{tabular*}{\textwidth}{@{\extracolsep{\fill}}lccccccccc@{}}
    \toprule
    \multirow{2}{*}{Model} & \multicolumn{3}{c}{Slight flooding} & \multicolumn{3}{c}{Severe flooding} & \multicolumn{3}{c}{Extreme flooding} \\
    \cmidrule(lr){2-4} \cmidrule(lr){5-7} \cmidrule(lr){8-10}
     & Precision & Recall & RMSE & Precision & Recall & RMSE & Precision & Recall & RMSE \\
    \midrule
    \rlap{100-year Return Period test set} & & & & & & & & & \\
    \quad Bicubic interpolation & 0.114 & 0.215 & 0.868 & 0.084 & 0.134 & 0.933 & 0.239 & 0.403 & 2.292 \\
    \quad w/o topographic guidance, zero-shot & 0.223 & 0.160 & 0.434 & 0.154 & 0.099 & 0.729 & 0.635 & 0.329 & 2.219 \\
    \quad TG-PFT, zero-shot & 0.382 & 0.314 & 0.335 & 0.306 & 0.239 & 0.592 & 0.818 & 0.615 & 1.368 \\
    \quad w/o topographic guidance, fine-tuned & 0.555 & 0.476 & 0.250 & 0.570 & 0.481 & 0.430 & 0.900 & 0.755 & 0.899 \\
    \quad TG-PFT, fine-tuned & 0.764 & 0.692 & 0.159 & 0.734 & 0.723 & 0.242 & 0.936 & 0.912 & 0.402 \\
    \quad w/o topographic guidance, from scratch & 0.587 & 0.533 & 0.232 & 0.602 & 0.527 & 0.396 & 0.912 & 0.787 & 0.818 \\
    \quad TG-PFT, from scratch & 0.724 & 0.678 & 0.171 & 0.697 & 0.696 & 0.255 & 0.930 & 0.898 & 0.449 \\
    \rlap{Cyclone Gabrielle} & & & & & & & & & \\
    \quad Bicubic interpolation & 0.097 & 0.236 & 0.858 & 0.081 & 0.175 & 0.958 & 0.169 & 0.437 & 2.123 \\
    \quad w/o topographic guidance, zero-shot & 0.201 & 0.172 & 0.484 & 0.156 & 0.118 & 0.776 & 0.534 & 0.332 & 2.106 \\
    \quad TG-PFT, zero-shot & 0.329 & 0.336 & 0.513 & 0.275 & 0.267 & 0.796 & 0.670 & 0.637 & 1.592 \\
    \quad w/o topographic guidance, fine-tuned & 0.461 & 0.445 & 0.381 & 0.452 & 0.404 & 0.616 & 0.796 & 0.712 & 1.165 \\
    \quad TG-PFT, fine-tuned & 0.599 & 0.613 & 0.348 & 0.549 & 0.578 & 0.536 & 0.801 & 0.858 & 0.898 \\
    \quad w/o topographic guidance, from scratch & 0.494 & 0.507 & 0.392 & 0.486 & 0.452 & 0.619 & 0.794 & 0.751 & 1.150 \\
    \quad TG-PFT, from scratch & 0.589 & 0.619 & 0.345 & 0.545 & 0.576 & 0.525 & 0.803 & 0.853 & 0.921 \\
    \rlap{Validation split} & & & & & & & & & \\
    \quad Bicubic interpolation & 0.107 & 0.227 & 0.736 & 0.092 & 0.147 & 0.856 & 0.238 & 0.324 & 2.194 \\
    \quad w/o topographic guidance, zero-shot & 0.208 & 0.163 & 0.412 & 0.159 & 0.102 & 0.716 & 0.587 & 0.281 & 2.099 \\
    \quad TG-PFT, zero-shot & 0.346 & 0.327 & 0.396 & 0.274 & 0.244 & 0.664 & 0.709 & 0.585 & 1.455 \\
    \quad w/o topographic guidance, fine-tuned & 0.569 & 0.491 & 0.244 & 0.566 & 0.486 & 0.422 & 0.886 & 0.736 & 0.927 \\
    \quad TG-PFT, fine-tuned & 0.770 & 0.691 & 0.157 & 0.729 & 0.718 & 0.243 & 0.928 & 0.897 & 0.489 \\
    \quad w/o topographic guidance, from scratch & 0.602 & 0.549 & 0.221 & 0.598 & 0.538 & 0.380 & 0.902 & 0.769 & 0.845 \\
    \quad TG-PFT, from scratch & 0.745 & 0.677 & 0.165 & 0.704 & 0.692 & 0.256 & 0.925 & 0.876 & 0.589 \\
    \bottomrule
  \end{tabular*}
\end{table*}

\section{Zero-Shot Evaluation, Fine-Tuning, and Training from Scratch}
\label{sec:supp_pretraining}

\begin{figure}[t]
  \centering
  \includegraphics[width=\columnwidth]{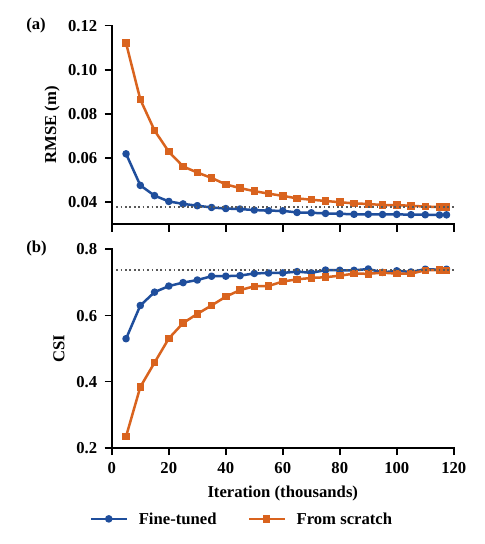}
  \caption{
  (a) RMSE and (b) CSI of TG-PFT on the validation split of the P\={o}rangahau catchment during the fine-tuning and the training from scratch at $s=8$.
  The metrics are evaluated every 5,000 iterations with the EMA parameters.
  Each metric is computed within each patch and then averaged over the patches, so the values differ from those in \cref{tab:supp_q3_catchment}.
  The dotted lines mark the final values of the training from scratch.
  }
  \label{fig:supp_convergence}
\end{figure}

In the zero-shot setting, both models perform far worse in the P\={o}rangahau catchment than when they are fine-tuned or trained from scratch, as shown in \cref{tab:q3_catchment,tab:supp_q3_catchment}.
TG-PFT in this setting still outperforms the bicubic interpolation of $\mathbf{X}_\mathrm{c}$ in every metric on all three evaluation sets of this catchment, as shown in \cref{tab:supp_q3_catchment,tab:supp_q3_catchment_levels}.
The refinement that TG-PFT learns in the Gisborne catchments thus generalizes to this unseen catchment without any of its data.
In contrast, the model without topographic guidance in the zero-shot setting has a lower recall than the bicubic interpolation on all three sets.
Topographic guidance therefore improves out-of-distribution generalization to this unseen catchment.

For TG-PFT, the fine-tuned model performs slightly better than the model trained from scratch on the 100-year Return Period test set and the validation split and slightly worse on Cyclone Gabrielle.
The fine-tuned model, however, converges faster, as shown in \cref{fig:supp_convergence}.
The pre-training and fine-tuning paradigm is therefore worth studying for flood map downscaling.
A new catchment may lack the fine-grid flood maps needed to train a model from scratch, as fine-grid simulations are computationally expensive~\cite{he2023deep}.
For example, long short-term memory models pre-trained in the data-rich conterminous United States and fine-tuned in central Chile and China predicted streamflow significantly better than locally trained models~\cite{ma2021transferring}.

The gap between fine-tuning and training from scratch depends on several factors, such as the number of training iterations~\cite{he2019rethinking,kornblith2019better} and the amount of target data~\cite{kornblith2019better,he2019rethinking,raghu2019transfusion}.
A large difference between the source and target domains, for example in the topography of the catchments or the magnitude of the floods, can also reduce the benefit of fine-tuning over training from scratch~\cite{kornblith2019better}.
How these factors affect the transferability of TG-PFT between catchments remains to be explored.

\section{Temporal Context in the Coarse-Grid Input}
\label{sec:supp_dt}

RSwinUNet and CBAM-GAN take the coarse-grid flood maps at several output time steps as the input~\cite{song2026enhancing,shen2026attention}, and this temporal context improves the performance~\cite{song2026enhancing}.
We therefore add the coarse-grid flood map of the water depth at $\Delta t$ before, or at $\Delta t$ before and after, the output time step of $\mathbf{X}_\mathrm{c}$ to the coarse-grid input of TG-PFT, with $\Delta t$ of 1 or 3~h.
As shown in \cref{tab:supp_q2_dt_test,tab:supp_q2_dt_val}, this temporal context also improves the performance of TG-PFT on both the 100-year Return Period test set and the validation split, with the best performance at $\Delta t = 3$~h.

\begin{table*}[t]
  \centering
  \small
  \caption{
  Performance of TG-PFT with the coarse-grid flood map of the water depth at $\Delta t$ before, or at $\Delta t$ before and after, the output time step of $\mathbf{X}_\mathrm{c}$ added to the coarse-grid input, on the 100-year Return Period test set at $s = 8$.
  Results are computed as in \cref{tab:benchmark}.
  The non-flooding level is omitted.
  Results style: \textbf{best}, \underline{second best}.
  }
  \label{tab:supp_q2_dt_test}
  \begin{tabular*}{\textwidth}{@{\extracolsep{\fill}}lcccccccc@{}}
    \toprule
    Model & RMSE & NSE & Correlation $\rho$ & Precision & Recall & CSI & PSNR & SSIM \\
    \midrule
    TG-PFT & 0.062 & 0.982 & 0.991 & 0.970 & 0.929 & 0.903 & 50.82 & \underline{0.996} \\
    \multicolumn{9}{@{}l}{With the preceding coarse-grid flood map, $\Delta t$ (h)} \\
    \quad 1 & 0.056 & 0.986 & \underline{0.993} & 0.969 & 0.940 & 0.912 & 51.78 & \textbf{0.997} \\
    \quad 3 & \textbf{0.051} & \textbf{0.988} & \textbf{0.994} & \textbf{0.972} & \textbf{0.944} & \textbf{0.919} & \textbf{52.58} & \textbf{0.997} \\
    \multicolumn{9}{@{}l}{With the preceding and following coarse-grid flood maps, $\Delta t$ (h)} \\
    \quad 1 & 0.054 & \underline{0.987} & \underline{0.993} & 0.969 & 0.941 & 0.913 & 52.02 & \textbf{0.997} \\
    \quad 3 & \underline{0.053} & \underline{0.987} & \textbf{0.994} & \underline{0.971} & \underline{0.943} & \underline{0.917} & \underline{52.27} & \textbf{0.997} \\
    \bottomrule
  \end{tabular*}
  \par\medskip
  \begin{tabular*}{\textwidth}{@{\extracolsep{\fill}}lccccccccc@{}}
    \toprule
    \multirow{2}{*}{Model} & \multicolumn{3}{c}{Slight flooding} & \multicolumn{3}{c}{Severe flooding} & \multicolumn{3}{c}{Extreme flooding} \\
    \cmidrule(lr){2-4} \cmidrule(lr){5-7} \cmidrule(lr){8-10}
     & Precision & Recall & RMSE & Precision & Recall & RMSE & Precision & Recall & RMSE \\
    \midrule
    TG-PFT & 0.808 & 0.738 & 0.151 & 0.751 & 0.759 & 0.217 & \underline{0.963} & 0.929 & 0.362 \\
    \multicolumn{10}{@{}l}{With the preceding coarse-grid flood map, $\Delta t$ (h)} \\
    \quad 1 & 0.823 & 0.760 & 0.141 & 0.767 & 0.788 & 0.195 & \underline{0.963} & 0.941 & 0.322 \\
    \quad 3 & \textbf{0.840} & \textbf{0.779} & \textbf{0.128} & \textbf{0.789} & \textbf{0.804} & \textbf{0.179} & \textbf{0.967} & \textbf{0.947} & \textbf{0.292} \\
    \multicolumn{10}{@{}l}{With the preceding and following coarse-grid flood maps, $\Delta t$ (h)} \\
    \quad 1 & 0.824 & 0.762 & 0.141 & 0.767 & 0.787 & 0.194 & 0.962 & \underline{0.943} & 0.309 \\
    \quad 3 & \underline{0.830} & \underline{0.769} & \underline{0.138} & \underline{0.772} & \underline{0.792} & \underline{0.188} & \underline{0.963} & \underline{0.943} & \underline{0.299} \\
    \bottomrule
  \end{tabular*}
\end{table*}

\begin{table*}[t]
  \centering
  \small
  \caption{
  As \cref{tab:supp_q2_dt_test}, but on the validation split.
  }
  \label{tab:supp_q2_dt_val}
  \begin{tabular*}{\textwidth}{@{\extracolsep{\fill}}lcccccccc@{}}
    \toprule
    Model & RMSE & NSE & Correlation $\rho$ & Precision & Recall & CSI & PSNR & SSIM \\
    \midrule
    TG-PFT & 0.054 & 0.977 & 0.988 & 0.970 & 0.933 & 0.907 & 51.88 & \underline{0.997} \\
    \multicolumn{9}{@{}l}{With the preceding coarse-grid flood map, $\Delta t$ (h)} \\
    \quad 1 & 0.044 & 0.984 & 0.992 & 0.971 & 0.940 & 0.914 & 53.82 & \textbf{0.998} \\
    \quad 3 & \underline{0.038} & \underline{0.988} & \underline{0.994} & \underline{0.975} & \underline{0.945} & \underline{0.922} & \underline{55.10} & \textbf{0.998} \\
    \multicolumn{9}{@{}l}{With the preceding and following coarse-grid flood maps, $\Delta t$ (h)} \\
    \quad 1 & 0.043 & 0.985 & 0.993 & 0.972 & 0.942 & 0.917 & 54.01 & \textbf{0.998} \\
    \quad 3 & \textbf{0.037} & \textbf{0.989} & \textbf{0.995} & \textbf{0.977} & \textbf{0.947} & \textbf{0.926} & \textbf{55.47} & \textbf{0.998} \\
    \bottomrule
  \end{tabular*}
  \par\medskip
  \begin{tabular*}{\textwidth}{@{\extracolsep{\fill}}lccccccccc@{}}
    \toprule
    \multirow{2}{*}{Model} & \multicolumn{3}{c}{Slight flooding} & \multicolumn{3}{c}{Severe flooding} & \multicolumn{3}{c}{Extreme flooding} \\
    \cmidrule(lr){2-4} \cmidrule(lr){5-7} \cmidrule(lr){8-10}
     & Precision & Recall & RMSE & Precision & Recall & RMSE & Precision & Recall & RMSE \\
    \midrule
    TG-PFT & 0.870 & 0.795 & 0.135 & 0.815 & 0.819 & 0.205 & 0.957 & 0.940 & 0.417 \\
    \multicolumn{10}{@{}l}{With the preceding coarse-grid flood map, $\Delta t$ (h)} \\
    \quad 1 & 0.866 & 0.797 & 0.129 & 0.808 & 0.815 & 0.191 & 0.956 & 0.945 & 0.331 \\
    \quad 3 & \underline{0.881} & \underline{0.817} & \underline{0.112} & \underline{0.832} & \underline{0.836} & \underline{0.167} & \underline{0.963} & \underline{0.953} & \underline{0.281} \\
    \multicolumn{10}{@{}l}{With the preceding and following coarse-grid flood maps, $\Delta t$ (h)} \\
    \quad 1 & 0.871 & 0.804 & 0.128 & 0.815 & 0.822 & 0.187 & 0.957 & 0.948 & 0.321 \\
    \quad 3 & \textbf{0.890} & \textbf{0.820} & \textbf{0.108} & \textbf{0.840} & \textbf{0.848} & \textbf{0.160} & \textbf{0.965} & \textbf{0.956} & \textbf{0.271} \\
    \bottomrule
  \end{tabular*}
\end{table*}

\section{Limitations}
\label{sec:supp_limitations}

Our experiments are conducted only in the Gisborne catchments and the P\={o}rangahau catchment, with Cyclone Gabrielle as the only historical event.
Except for TG-PFT in \cref{tab:benchmark}, each model is trained once with one random seed.
The contribution of each fine-grid topographic feature is measured at $s=8$ and may differ at other downscaling factors.
Zero-shot evaluation, fine-tuning, and training from scratch need further comparison with different numbers of training iterations, different sizes of the fine-tuning dataset, and pre-training in more catchments (\cref{sec:supp_pretraining}).

\end{document}